\documentclass[10pt,twocolumn,letterpaper]{article}

\usepackage[pagenumbers]{cvpr}

\usepackage{multirow}
\usepackage{array}
\usepackage{tabularx}
\usepackage{booktabs}
\usepackage{makecell}
\usepackage{graphicx}
\usepackage{tcolorbox}
\tcbuselibrary{skins,breakable}
\newtcolorbox{promptframe}{%
  enhanced, sharp corners, boxrule=0.4pt,
  colback=black!2, colframe=black!45,
  left=4pt, right=4pt, top=2pt, bottom=2pt,
  before upper={%
    \renewenvironment{quote}{\list{}{\leftmargin=6pt\rightmargin=4pt\topsep=2pt\partopsep=0pt\parsep=1pt}\item\relax}{\endlist}%
  }}
\usepackage{tikz}
\usetikzlibrary{positioning,arrows.meta,patterns,calc,fit,backgrounds,decorations.pathreplacing}

\DeclareMathOperator{\pre}{pre}
\DeclareMathOperator{\eff}{eff}

\newtcolorbox[auto counter, number within=section]{promptbox}[2][]{%
  enhanced, breakable, sharp corners, boxrule=0.4pt,
  colback=black!2, colframe=black!45,
  fonttitle=\footnotesize\bfseries,
  title={Prompt~\thetcbcounter: #2},
  label={#1}, label type=promptbox,
  left=4pt, right=4pt, top=3pt, bottom=3pt}
\AtBeginDocument{%
  \crefname{promptbox}{Prompt}{Prompts}%
  \Crefname{promptbox}{Prompt}{Prompts}}

\definecolor{linkblue}{rgb}{0.21,0.49,0.74}
\usepackage[pagebackref,breaklinks,colorlinks,allcolors=linkblue]{hyperref}
\usepackage{placeins}
\usepackage{stfloats}

\title{\raisebox{-0.22em}{\includegraphics[height=1.15em]{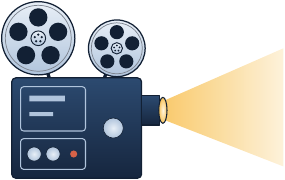}}\hspace{0.12em}CineDirector: Grounding Narrative Progression in Observation\\for Multi-Shot Video Generation}

\author{%
Anqi Li\textsuperscript{1,*}\quad
Junhao Du\textsuperscript{1}\quad
Xinyuan Chen\textsuperscript{2,\ensuremath{\dagger}}\quad
Guo Lu\textsuperscript{1,\ensuremath{\ddagger}}\\[0.5em]
\textsuperscript{1}Shanghai Jiao Tong University\\
\textsuperscript{2}Shanghai Artificial Intelligence Laboratory\\[0.4em]
{\small Project page: \url{https://github.com/lianqi1008/CineDirector}}
}

\begin{document}

\twocolumn[{%
\renewcommand\twocolumn[1][]{#1}%
\maketitle
\begin{center}
    \includegraphics[width=\linewidth]{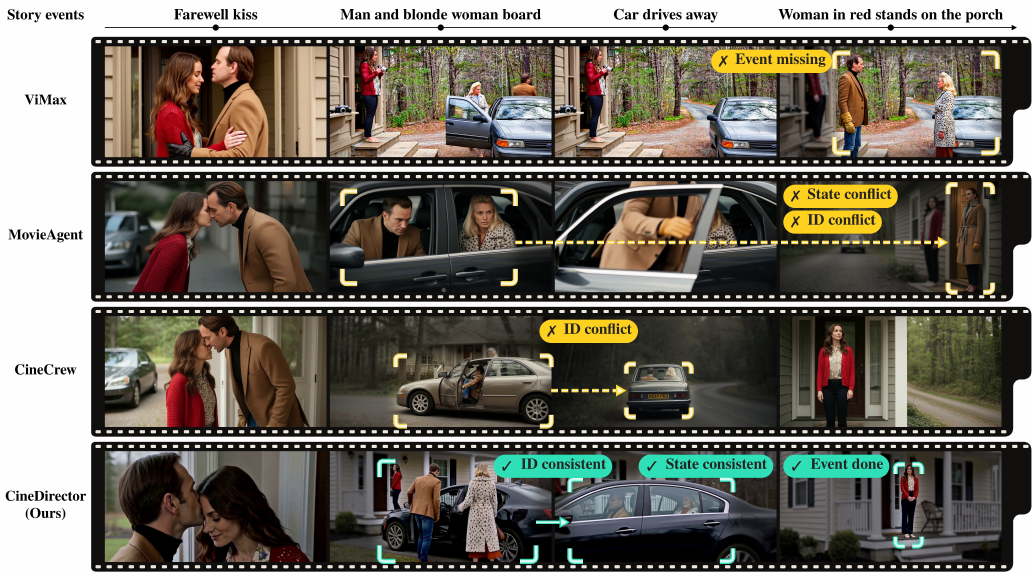}
    \captionof{figure}{\textbf{The farewell scene generated by four
    systems.} The timeline on top lists the four story events the scene
    must contain, and each column shows the frames of every system at one
    event. ViMax never lets the car leave, MovieAgent brings a
    boarded traveler back to the house, and
    CineCrew drives away a car other than the one the travelers boarded.
    CineDirector keeps the travelers and the car consistent across cuts and
    completes every event.}
    \label{fig:teaser}
\end{center}
\vspace{4pt}

}]
\begingroup
\renewcommand{\thefootnote}{*}
\footnotetext{Work done during an internship at Shanghai AI Laboratory.}
\renewcommand{\thefootnote}{\ensuremath{\dagger}}
\footnotetext{Project lead.}
\renewcommand{\thefootnote}{\ensuremath{\ddagger}}
\footnotetext{Corresponding author.}
\endgroup

\begin{abstract}
Multi-shot video generation increasingly aims to tell a story across shots
like a film scene. Recent generators keep characters and environments
recognizable across cuts, but a consistent narrative also requires events to
occur in order and their resulting states to persist across shots. Existing
systems follow the plan, so a partially rendered action counts as completed
and a state a later shot breaks goes unnoticed. We present
\textbf{CineDirector}, an agentic framework that, like a director reviewing
each take, grounds narrative progression in observation: an event is completed
only when the footage shows it. Only what a reviewer verifies in each clip
enters a Narrative Memory, from which the rest of the scene is planned and its
references drawn. Because a clip may show only part of an event, events,
shots, and generation units are planned as separate layers, so a later unit
finishes it. We build CineBench from film scenes cut mid-action, with
shot-specified and narrative-driven tasks scored on event fidelity and state
consistency. CineDirector surpasses the strongest baselines on both, raising
state transition accuracy from 0.517 to 0.658 with a given shot list and event
completion from 0.703 to 0.938 with self-designed shots, without sacrificing
visual quality. Our results show the footage, not the plan, should drive the
story.
\end{abstract}

\section{Introduction}
\label{sec:intro}

Multi-shot video generation is moving toward scenes that tell a story across
shots as a film scene does. Recent systems keep characters recognizable
across cuts by carrying a visual memory from shot to
shot~\cite{zhang2025storymem} or by generating all shots of a scene
jointly~\cite{meng2025holocine}, and agentic systems plan every shot before
rendering it~\cite{vimax2026,wu2025movieagent,chen2026cinecrew}. Appearance
still drifts at times, but a film scene also asks for more than a consistent
look. Its events must occur in their required
order, and the states they change must hold in later shots, even when a cut
falls in the middle of an action or a character leaves the frame. We call
this \emph{narrative consistency}. In the farewell of \cref{fig:teaser},
every agentic system renders the kiss, yet none completes the story. ViMax
never lets the car leave. MovieAgent seats both travelers and then brings
one back to the house, and CineCrew drives away a car other than the one
they boarded, so the travelers never depart. Only CineDirector carries the same
travelers in the same car from the boarding to the departure and leaves the
woman in red alone at home.

These broken stories share a cause. Nothing in these systems records what the
video has actually shown, so each next shot follows the progress the plan
intended. Visual memories and joint generation carry how entities looked, not
which events took place, and nothing ties the references of a later shot to
what has happened, so it can draw a car other than the one boarded. An agent
that reviews each clip, as CineCrew~\cite{chen2026cinecrew} does, accepts or
rejects the clip as a whole and then moves on to the next planned shot, so
whatever an accepted clip left unfinished is assumed done by every later
shot. EvoState~\cite{yin2026evostate} writes the appearance observed in each
shot back into memory, so its memory also leaves the progress of events
unrecorded. The plan can be right while the video is wrong.

Film directors avoid this by reviewing each take for what it actually captured and
adjusting the remaining shots to match it. \textbf{CineDirector} brings this
practice into generation and grounds narrative progression in observation
under one rule: \emph{an event is completed only when the footage shows it}. A reviewer inspects each generated clip, and only the
events and state changes it verifies enter a Narrative Memory from which the rest
of the scene is planned. An event the clip did not show stays pending and is
planned again, while the events the scene must contain stay fixed, so a
failure cannot be escaped by dropping an event. The same
memory decides which stored frames may condition the next clip, so the car
and the people of a later shot are drawn from frames that agree with what
review has verified.

An event that a clip shows only in part also stays pending, and its
remaining part must be continued rather than restarted. This requires that a
generation call not be tied to a whole shot. If each planned shot is
generated in one call, a clip that shows half of an event can only be
accepted as done or discarded, and a failure late in a long take forces the
whole take to be regenerated. CineDirector therefore plans three layers:
events fix what happens and in which order, shots decide how the scene is
filmed, and \emph{units} decide what one generation call produces. A shot can
then span several units, each advancing its events only as far as the
footage shows. A unit in which a character reaches a door but does not open
it is kept with the opening still pending, and a rejected unit is regenerated
without changing what earlier units committed.

Existing benchmarks check whether an event appears within a clip or whether a
prescribed attribute persists, but not whether the states that events change
survive later cuts. We therefore build CineBench on film scenes in which cuts fall
in the middle of actions and characters leave and re-enter the frame. A
shot-specified task gives the shot list, and a narrative-driven task leaves
the shot design to the system. Each task is scored only on what its own
input specifies, so no system is penalized for shots it was free to design.
Both are scored on event fidelity and on state consistency, which separates a
state that is never shown from one that is shown and later contradicted
(\cref{fig:state_cases}). CineDirector outperforms the strongest baseline of
each task on both criteria.
On the shot-specified task, it raises state transition accuracy from 0.517 to
0.658 over the strongest multi-shot generator and also leads in visual
quality and visual consistency. On the narrative-driven task, it raises event
completion from 0.703 to 0.938 over the strongest agentic system. Ablations
attribute the gains on states mainly to writing memory from review and those
on events mainly to the unit layer.

Our contributions are as follows.
\begin{itemize}
    \item Observation-grounded narrative progression, in which a Narrative Memory of
    completed events and current states admits only the changes that review
    verifies in an accepted unit, keeps unrealized events pending, and decides
    which stored frames may condition later units.
    \item Layered planning in CineDirector, which separates events, shots, and
    units, so that a shot spans several generation calls, a partially realized
    action is continued in the next unit, and a failed unit is regenerated alone.
    \item CineBench, which poses shot-specified generation on 30 film scenes
    and narrative-driven generation on 20, scores each task only on what its input
    specifies, and reports event fidelity and state consistency alongside
    appearance.
\end{itemize}

\section{Related Work}
\label{sec:related_work}

\noindent\textbf{Multi-shot video generation.}
One line of work makes the generator responsible for consistency across
shots. StoryDiffusion~\cite{zhou2024storydiffusion} shares self-attention
across frames so that a subject keeps its appearance, and later models extend
attention to all shots of a scene, conditioned on cut positions and per-shot
descriptions~\cite{guo2025lct,kara2025shotadapter,meng2025holocine}, or encode
shot transitions in positional
embeddings~\cite{wang2026multishotmaster}. Sparse routing
keeps this context affordable for minute-long
videos~\cite{cai2025moc,jia2026moga}. Autoregressive methods instead generate
one shot at a time, chaining clips through their last
frames~\cite{oh2023mevg}, continuing in context~\cite{he2025cut2next}, or
conditioning on a memory of keyframes selected from earlier
shots~\cite{zhang2025storymem,an2026onestory}, while keyframe and storyboard
methods fix the look of every shot before synthesizing its
motion~\cite{xiao2025captaincinema,zhang2026stage}. These methods carry
forward how entities looked but not whether an action was completed, which
our Narrative Memory records.

\noindent\textbf{Agentic planning for multi-shot video.}
A second line places a planner in front of the generator. Large language
models (LLMs) expand a prompt into scenes, entities, and
layouts~\cite{lin2023videodirectorgpt,long2024videostudio,wang2024dreamrunner}
or into shot specifications checked before
rendering~\cite{zheng2024vgot}, and agentic systems assign film-production
roles such as scriptwriter, director, and cinematographer to cooperating
agents~\cite{zhuang2024vlogger,xie2024dreamfactory,hu2024storyagent,wu2025movieagent,huang2026filmaster,vimax2026},
also in animation and virtual 3D
spaces~\cite{li2024animdirector,xu2025filmagent}. Feedback on the generated
output drives a growing number of them. VideoRepair~\cite{lee2024videorepair}
refines the regions that disagree with the prompt,
AniMaker~\cite{shi2025animaker} searches over candidate clips, and
CineCrew~\cite{chen2026cinecrew} critiques each clip and revises its
specification until it is accepted, with
VideoGen-Agent~\cite{li2026videogenagent} training such an agent with
reinforcement learning. EvoState~\cite{yin2026evostate} writes
the entity states observed in each shot, such as a changed costume, into a
visual state memory and restates the next planned shot in terms of them, much
as language agents write reflections to memory to inform later
decisions~\cite{park2023generativeagents,shinn2023reflexion}. In all of them,
later shots still assume the planned events done, whereas CineDirector plans
them from the events that review verifies.

\begin{figure*}[t]
\centering
\input{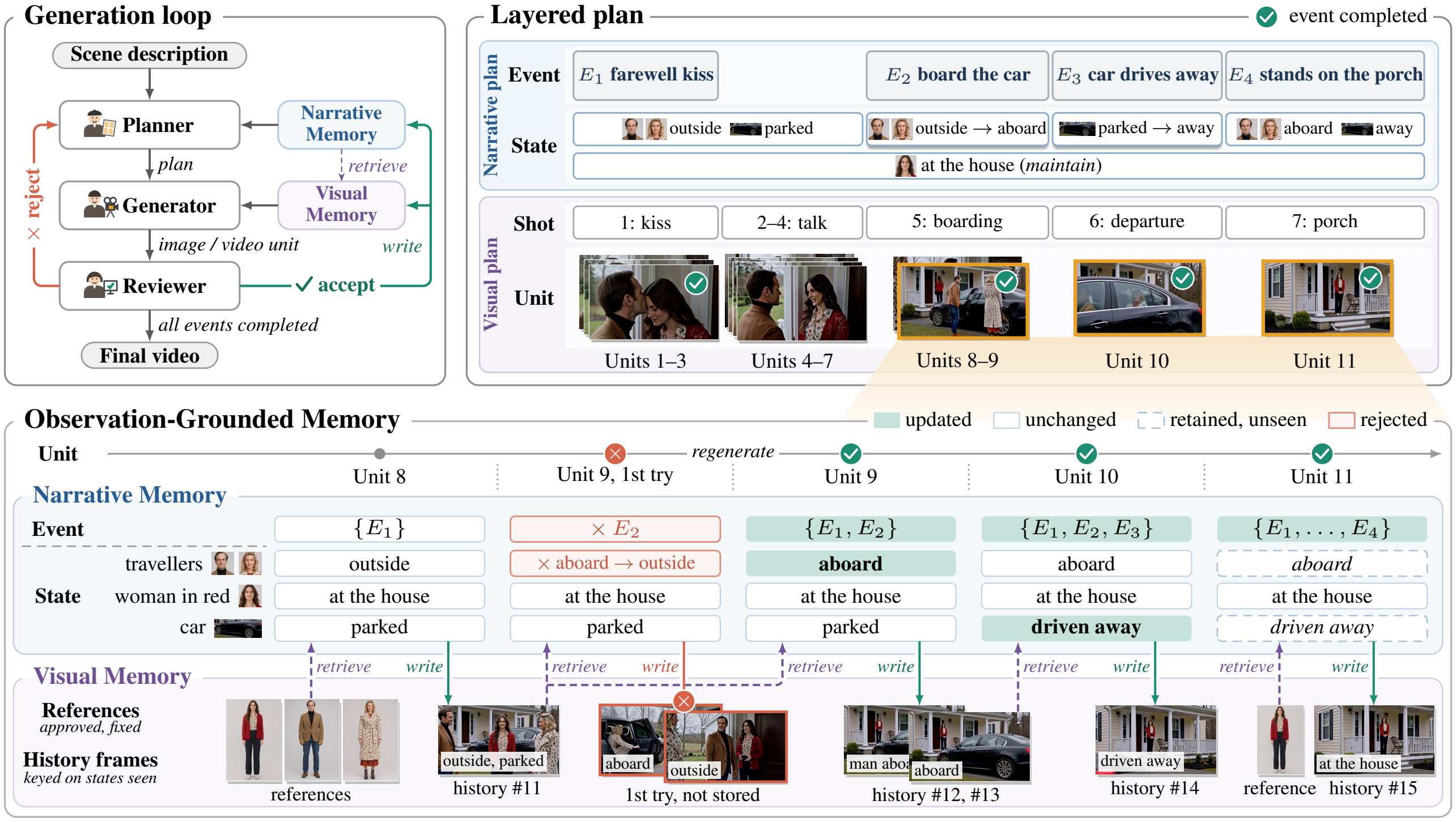}
\caption{%
\textbf{Overview of CineDirector.} A planner, a video generator and a
reviewer produce a scene unit by unit. Only accepted units are written to
memory, and a rejected unit returns to planning without a write. The layered plan
fixes events and the states they change, then drafts shots and units. Below,
Narrative Memory shows its contents after each turn on Units~8 to~11, and
Visual Memory the frames these turns write and retrieve, each keyed on the
states review observed in it. The rejected first try of Unit~9 writes
nothing, and states out of view keep their last observed value.}
\label{fig:framework}
\end{figure*}

\noindent\textbf{Benchmarks for video generation.}
VBench~\cite{huang2024vbench} and EvalCrafter~\cite{liu2023evalcrafter} score
visual quality, temporal consistency, and prompt alignment, and later suites add
physical commonsense and intrinsic
faithfulness~\cite{bansal2024videophy,zheng2025vbench2}. Closer to our task,
several benchmarks test change within a single clip: dynamic attribute
binding~\cite{sun2024t2vcompbench} and transitions from an initial to a final
state~\cite{feng2024tcbench}. Story benchmarks check whether each of two to
four consecutive events is presented~\cite{wang2024storyeval}, or that a
prescribed costume change persists across generated
shots~\cite{yin2026evostate}, and
ViStoryBench~\cite{zhuang2025vistorybench} and
MovieBench~\cite{wu2024moviebench} target story visualization and movie-level
generation data. CineBench instead asks whether the events of a scene occur
in order across shots and their states survive later cuts.

\section{CineDirector}
\label{sec:method}

Given the textual description of a scene, CineDirector generates one
multi-shot video one unit at a time. \cref{fig:framework} gives an overview: a planner, a video generator, and a
reviewer share two memories. The planner first
drafts a layered plan of the whole scene. A rolling loop then generates and
reviews each unit, and only what review saw in an accepted unit is written to
memory. All components are off-the-shelf models used without training.

\subsection{Problem Formulation}
\label{sec:method:setting}

The input describes the characters, the environment, the target duration, and the
dialogue of a scene. In the \emph{shot-specified} task it also gives an
ordered list of shots with their durations, composition, and actions. In the \emph{narrative-driven} task it gives only
the essential events and the ending, and the system must design the shots
itself. The output video concatenates the accepted units $u_1,\dots,u_K$,
where a \emph{unit} is the clip returned by one generation call and $k$
always counts accepted units. The goals below are defined on the scene as a
whole.

\noindent\textbf{States and events.}
A \emph{state} $s$ is one attribute of one entity, and $s=x$ asserts that
$s$ takes the value $x$. An \emph{event} $e$ is an action the video must show. Its
\emph{preconditions} $\pre(e)$ are the state values that must hold
before $e$ can start, its \emph{effects} $\eff(e)$ are the state
values $e$ is expected to leave behind, possibly none, and its completion condition states
what the video must show for $e$ to count as done. In the farewell scene of
\cref{fig:framework}, where $\mathrm{loc}(\text{man})=\text{aboard}$ reads
``the man is in the car'', boarding the car has
\begin{equation}
\begin{aligned}
\pre(e)&=\{\mathrm{loc}(\text{car})=\text{parked},\ \mathrm{loc}(\text{man})=\text{outside}\},\\
\eff(e)&=\{\mathrm{loc}(\text{man})=\text{aboard}\}.
\end{aligned}
\label{eq:pre-eff}
\end{equation}

\noindent\textbf{Scene goals.}
The goals set by the input differ in \emph{when} they must hold, as
summarized in \cref{tab:goals}. A required event, once completed, stays
completed: the man has boarded the car even if a later event takes him out
of it again. A maintained state must hold even while its entity is off
screen. In addition, every line of dialogue must be spoken by its
assigned character. The target duration only sets the pacing.

\subsection{Observation-Grounded Memory}
\label{sec:method:memory}

Memory decides which states the rest of the scene may assume. If the planner
wrote $\eff(e)$ into memory as soon as it requested $e$, every later
unit would be planned from a change that may never have appeared on screen.
CineDirector therefore writes its two memories only from the review of
accepted units.

\begin{table}[t]
\centering\footnotesize
\setlength{\tabcolsep}{3pt}
\caption{\textbf{Scene goals} and their examples in the farewell scene of
\cref{fig:framework}. The three goal types differ in when they must hold.}
\label{tab:goals}
\begin{tabular}{@{}lll@{}}
\toprule
Goal & Must hold & Example \\
\midrule
Required event & completed at some point & the farewell kiss \\
\midrule
Final state & at the end of the scene & the car is away \\
\midrule
Maintained state & \makecell[tl]{throughout one event\\or the scene} & \makecell[tl]{the woman in red\\is at the house} \\
\bottomrule
\end{tabular}
\end{table}

\emph{Visual Memory} holds what entities look like: the approved references
for characters, props, and the environment, and, from each accepted unit,
the sampled frames in which review observed a state change together with its
last frame, each stored with what review observed in it. \emph{Narrative Memory} holds where the story stands. After
$k$ accepted units it contains the current value $S_k(s)$ of every tracked
state, the set $C_k$ of completed events, and a dialogue ledger $D_k$ that
records, for each line, the words verified in the audio as spoken by the
assigned character. Initially every state is unknown, $S_0(s)=\bot$, unless
the input gives its value, and $C_0$ and $D_0$ are empty. Review of
$u_k$ returns, for each tracked state, an observation $o_k(s)$, which is the
value the unit shows or $\bot$ when the state cannot be seen in $u_k$. The
write rules are
\begin{gather}
S_k(s)=\begin{cases} o_k(s), & o_k(s)\neq\bot,\\ S_{k-1}(s), & o_k(s)=\bot,\end{cases}
\label{eq:state-write}\\
C_k=C_{k-1}\cup\{\,e : \text{review verifies that } u_k \text{ completes } e\,\},
\label{eq:milestone-write}
\end{gather}
and $D_k$ likewise adds the words of $u_k$ that review verifies as spoken by
the assigned character. These rules have
three consequences. First, $\eff(e)$ does not appear
in \cref{eq:state-write}, so a planned effect enters memory only through an
observation. An event that is not yet in $C_k$ remains \emph{pending} and is
planned again. Second, completed events and current states are stored
separately. $C_k$ only grows, whereas $S_k$ can be overwritten, so a later
event can take the man out of the car without undoing the record that he
boarded it. Third, a state that cannot be seen keeps its last observed value
instead of being cleared or filled in from the plan. In \cref{fig:framework},
Unit~9 shows both travelers getting in, and memory sets both to
\emph{aboard}. They remain aboard through Unit~10, and Unit~11 retains this
value although they are no longer in view.

Narrative Memory also governs what is drawn from Visual Memory. Memories
that select frames by appearance alone would condition a shot after a
costume change on a portrait taken before it. A stored image is therefore
eligible only if the states review observed in it agree with $S_k$, and
eligible images are ranked by recency and quality. In \cref{fig:framework},
once Unit~9 is accepted, the frames stored from Unit~8 and from early in
Unit~9 show the travelers outside, conflict with \emph{aboard}, and are no
longer retrieved, while Unit~10 continues the take from the last frame of
Unit~9.

\subsection{Layered Planning of Events, Shots, and Units}
\label{sec:method:timeline}

Because memory records only what is observed, later units must be able to
continue an event that a unit realized only in part. CineDirector therefore plans three separate layers, shown as
the rows of the layered plan at the top right of \cref{fig:framework}: (1)~\emph{events} fix what must
happen, in which order, and which states it changes, (2)~\emph{shots} decide
how the scene is filmed, and (3)~\emph{units} decide what one generation call
produces. The narrative plan, events with their states, is fixed before
generation, whereas the visual plan, shots and units, is completed as review
reveals how far each unit got. One shot may span several units, so an event
left partial by one unit is continued by the next, and one unit may advance
several events. Because events are not bound to shots, an event may also
continue across a cut. In the farewell, four events are covered by seven
shots and realized by eleven units. Four consecutive units carry only the
conversation at the door, and the boarding shot spans two units.

\noindent\textbf{(1) Event layer: what happens and what it changes.}
The planner fixes the event layer before generation, together with the
states it involves: the states to track and their initial values, the
preconditions, effects, and completion condition of each event as in
\cref{eq:pre-eff}, and the states the scene must maintain. Events are linked by ordering
constraints of three types. A finish-to-start (FS) constraint from $e'$ to
$e$ requires $e'$ to be complete before $e$ begins, a start-to-start (SS)
constraint only requires $e'$ to have begun, and an overlap constraint lets
the two events run concurrently. The planner may also add \emph{supporting} events that make a
required event plausible. They are not scene goals.

\noindent\textbf{(2) Shot layer: how it is filmed.}
Shots decide the framing of each stretch of the scene independently of where
events begin and end. In the shot-specified task the given shots, their
order, and their durations are kept. In the narrative-driven task the shot
layer is drafted by the planner for the whole scene before generation and
revised as units are accepted.

\noindent\textbf{(3) Unit layer: what one call produces.}
Units are planned one at a time from memory and distribute the actions of a
shot over one or more generation calls, so how far a shot has progressed is
decided by review rather than by the plan. Every
boundary between two units is designed as either a \emph{continuation},
which opens the unit on the last frame of the previous accepted unit, or a
\emph{cut}, which opens a new take either from selected references or from a
first frame generated for the new framing. A continuation is planned when
the previous unit ended in the middle of an action or the next event follows
in the same take, and long chains of continuations are avoided because they
accumulate drift.

\begin{figure*}[t]
\centering
\begin{tikzpicture}[x=1cm, y=1cm, font=\rmfamily]
\def\fw{1.80}\def\fh{1.037}
\input{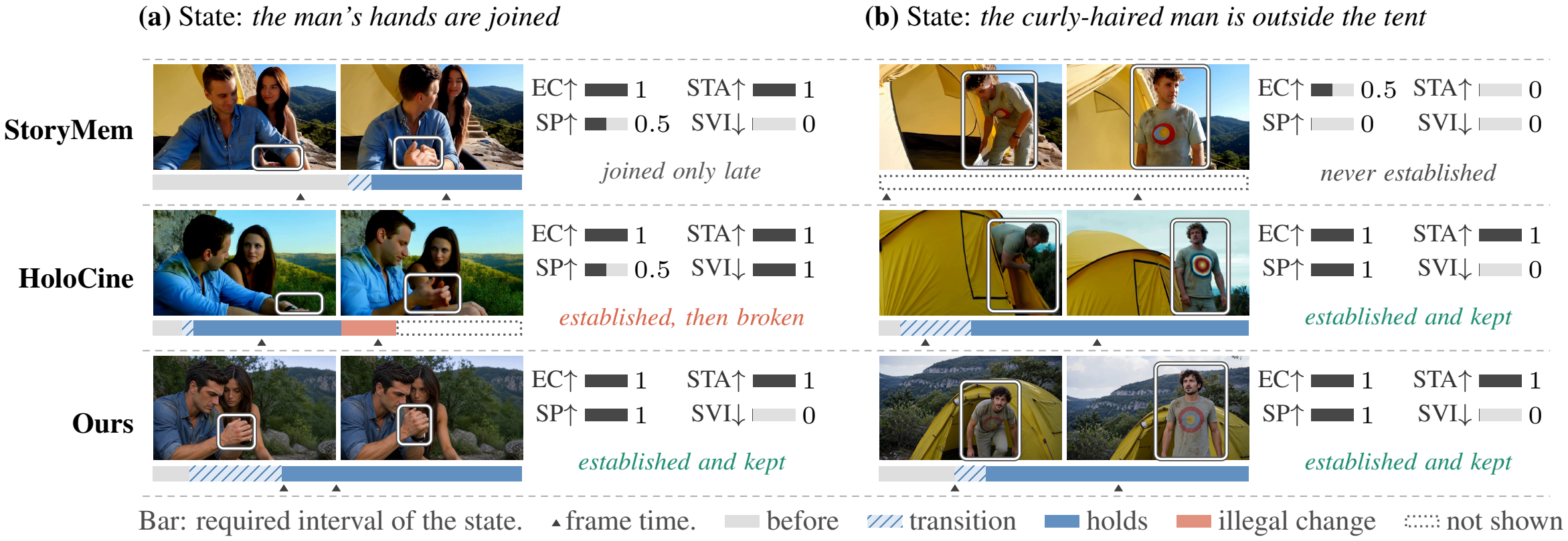}
\def\xa{1.95}\def\xb{9.13}\def\rs{1.44}
\pgfmathsetmacro{\pw}{\bw+3.08}
\scHead{\xa}{-0.30}{\textbf{(a)}~State: \emph{the man's hands are joined}}
\scHead{\xb}{-0.30}{\textbf{(b)}~State: \emph{the curly-haired man is outside the tent}}
\def\y{-0.20}
\scNameR{\xa-0.18}{\y}{\textbf{StoryMem}}
\scSeg{\xa}{\y}{0}{0.53}{off}{}\scSeg{\xa}{\y}{0.53}{0.593}{tr}{}\scSeg{\xa}{\y}{0.593}{1}{on}{}
\scFrames{\xa}{\y}{n_a_s1.jpg}{n_a_s2.jpg}{0.40}{0.795}
\scDetail{\xa}{\y}{1}{0.55}{0.78}{0.82}{1.00}\scDetail{\xa}{\y}{2}{0.30}{0.70}{0.56}{0.99}
\scScores{\xa}{\y}{1}{1}{0.5}{0}{joined only late}
\scSeg{\xb}{\y}{0}{1}{none}{}
\scFrames{\xb}{\y}{n_b_s1.jpg}{n_b_s2.jpg}{0.02}{0.70}
\scDetail{\xb}{\y}{1}{0.46}{0.08}{0.86}{0.99}\scDetail{\xb}{\y}{2}{0.36}{0.02}{0.78}{0.99}
\scScores{\xb}{\y}{0.5}{0}{0}{0}{\scVerdict{black!70}{never established}}
\def\y{-1.64}
\scNameR{\xa-0.18}{\y}{\textbf{HoloCine}}
\scSeg{\xa}{\y}{0}{0.08}{off}{}\scSeg{\xa}{\y}{0.08}{0.11}{tr}{}\scSeg{\xa}{\y}{0.11}{0.51}{on}{}
\scSeg{\xa}{\y}{0.51}{0.66}{bad}{}\scSeg{\xa}{\y}{0.66}{1}{none}{}
\scFrames{\xa}{\y}{n_a_h1.jpg}{n_a_h2.jpg}{0.295}{0.61}
\scDetail{\xa}{\y}{1}{0.68}{0.80}{0.93}{0.99}\scDetail{\xa}{\y}{2}{0.36}{0.62}{0.66}{0.98}
\scScores{\xa}{\y}{1}{1}{0.5}{1}{\scVerdict{\bad}{established, then broken}}
\scSeg{\xb}{\y}{0}{0.058}{off}{}\scSeg{\xb}{\y}{0.058}{0.248}{tr}{}\scSeg{\xb}{\y}{0.248}{1}{on}{}
\scFrames{\xb}{\y}{n_b_h1.jpg}{n_b_h2.jpg}{0.125}{0.59}
\scDetail{\xb}{\y}{1}{0.60}{0.10}{0.98}{0.97}\scDetail{\xb}{\y}{2}{0.58}{0.10}{0.89}{0.99}
\scScores{\xb}{\y}{1}{1}{1}{0}{\scVerdict{\good}{established and kept}}
\def\y{-3.08}
\scNameR{\xa-0.18}{\y}{\textbf{Ours}}
\scSeg{\xa}{\y}{0}{0.10}{off}{}\scSeg{\xa}{\y}{0.10}{0.35}{tr}{}\scSeg{\xa}{\y}{0.35}{1}{on}{}
\scFrames{\xa}{\y}{n_a_o1.jpg}{n_a_o2.jpg}{0.355}{0.497}
\scDetail{\xa}{\y}{1}{0.36}{0.57}{0.56}{0.89}\scDetail{\xa}{\y}{2}{0.32}{0.48}{0.50}{0.85}
\scScores{\xa}{\y}{1}{1}{1}{0}{\scVerdict{\good}{established and kept}}
\scSeg{\xb}{\y}{0}{0.205}{off}{}\scSeg{\xb}{\y}{0.205}{0.288}{tr}{}\scSeg{\xb}{\y}{0.288}{1}{on}{}
\scFrames{\xb}{\y}{n_b_o1.jpg}{n_b_o2.jpg}{0.205}{0.648}
\scDetail{\xb}{\y}{1}{0.45}{0.25}{0.77}{0.99}\scDetail{\xb}{\y}{2}{0.49}{0.08}{0.88}{0.99}
\scScores{\xb}{\y}{1}{1}{1}{0}{\scVerdict{\good}{established and kept}}
\foreach \yr in {-0.155,-1.595,-3.035,-4.475} {\scRule{\xa-0.10}{\xb+\pw-0.10}{\yr}}
\scLegend{\xa-0.15}{-0.20-2*\rs-\fh-0.62}
\end{tikzpicture}
\caption{%
\textbf{State metrics separate failures that event completion cannot.}
Campsite scene, shot-specified task. \textbf{(a)}~All systems complete the
event (EC\,=\,1), yet StoryMem~\cite{zhang2025storymem} joins the hands only late, HoloCine's~\cite{meng2025holocine} man parts
them again (SVI\,=\,1), and CineDirector keeps them joined. \textbf{(b)}~StoryMem
never shows the man leaving the tent: the state is never established, so STA
is 0 but SVI is unaffected.}
\label{fig:state_cases}
\end{figure*}

\subsection{Rolling Generation Loop}
\label{sec:method:loop}

Each turn of the loop plans the next unit from the current memory,
generates it, and reviews it. An accepted unit is committed to memory, and a
rejected one is repaired alone.

\noindent\textbf{Planning the next unit.}
After $k$ accepted units, the planner plans the next unit from $S_k$,
$C_k$, and $D_k$. A pending event $e\notin C_k$ is eligible when every FS
predecessor is in $C_k$, every SS predecessor has begun in an accepted unit,
and $\pre(e)$ holds in $S_k$. The unit receives one or more eligible
events, the dialogue not yet verified in $D_k$, and its boundary to the
previous unit as defined in \cref{sec:method:timeline}. The generation prompt describes
only this content, so the generator is not invited to stage later events
early.

\noindent\textbf{Review and acceptance.}
The reviewer examines sampled frames and the audio of the unit for identity,
state changes, event progress, dialogue and its speaker, and continuity with
the previous unit. Each judgment is \emph{verified}, \emph{violated}, or
\emph{unknown} and must cite the frames or audio that support it, and a
state judged unknown gives $o_k(s)=\bot$. A unit is accepted when no judgment is
violated and it makes verified progress: an event enters $C_k$, a new word of
dialogue enters $D_k$, or a state relevant to the unit takes a new value in
$S_k$. Progress does not require an event to finish, so Units~4 to~7 in
\cref{fig:framework}, which complete no event but deliver verified dialogue,
are committed by \cref{eq:state-write,eq:milestone-write} while the
boarding stays pending.

\noindent\textbf{Shot revision and local repair.}
In the narrative-driven task, each accepted unit also revises the shots not
yet generated: actions already in $C_k$ are removed from them, a shot left
with nothing to cover is dropped, and a pending event may be moved into a
later shot that did not originally plan it, so that its remaining effects are
staged where the scene can still show them. The revision changes how the
remaining events are filmed, never which events the scene must contain. A rejected
unit never reaches memory, so it is repaired without touching earlier units. It is regenerated, re-cut from takes already
generated for it, or replanned in its staging, always with the same
events. The first try of Unit~9 in \cref{fig:framework}, in which the
blonde woman sits down in the car and then stands outside it again, is
rejected, and Unit~9 is regenerated until a clip passes review.

\noindent\textbf{Completion.}
The loop stops when every scene goal of \cref{sec:method:setting} is
verified: every required event is in $C_K$, every final state holds in $S_K$,
every line is verified in $D_K$, and every maintained state is never
observed to be violated within its interval. The final cut joins the
accepted units in order. Supplementary \cref{sec:supp_method} gives the remaining
rules of the loop.

\section{CineBench}
\label{sec:benchmark}

Most existing benchmarks ask whether an event appears within a clip.
\textbf{CineBench} measures narrative consistency and also asks whether the
effect of the event holds in the shots that follow.

\subsection{Benchmark Construction}
\label{sec:benchmark_construction}
\label{sec:benchmark_gt}

CineBench comprises 31 scenes from 14 films, with a mean duration of
94\,s and 11.6 shots per scene. The source annotations record approximately
50 events, 26 states, and 12 state changes per scene. Of 175 characters
identified within individual scenes, 96 reappear after at least one
intervening shot, with gaps of up to 70.7\,s. Across 329 shot boundaries,
the annotations identify 1,381 instances of relations that persist across a cut.

CineBench defines two tasks, a shot-specified task on 30 scenes and a
narrative-driven task on 20 scenes. Both give the characters, the
environment, the target duration, and the dialogue. The
\textbf{shot-specified task} also gives the ordered shot list and tests
whether a system executes explicit shot-level constraints. The
\textbf{narrative-driven task} gives only the essential events and the
ending. The system must decide by itself how many shots to use, how to frame
them, and where each event falls, so this task tests autonomous cinematic
planning. Each task is scored
against its own ground truth, restricted to what its input specifies. Three
closed-source multimodal large language
models (MLLMs)~\cite{openai2026gpt6astra,anthropic2026opus55,google2026gemini4argon}
independently decide which annotated facts the input specifies, and a
separate judge adopts the facts they agree on, resolves disagreements against
the input, and leaves open any fact the source cannot support rather than
voting it in. We froze both sets of requirements before scoring any
generated video. \cref{tab:cinebench_overview} summarizes the evaluation
requirements for each task. Supplementary \cref{tab:benchmark_gt} reports
the full counts.

\subsection{Evaluation Metrics}
\label{sec:benchmark_metrics}

We report seven metric families. Four measure appearance and dialogue. (1)~\textbf{Visual quality}~\cite{schuhmann2022laion,huang2024vbench}
scores aesthetics and imaging. (2)~\textbf{Visual consistency} covers the
completeness and the intra- and inter-shot similarity of required
entities~\cite{deng2019arcface,oquab2023dinov2,radford2021clip}.
(3)~\textbf{Text-video alignment} (shot-specified only) compares each shot
and the scene with the input. (4)~\textbf{Dialogue
fidelity}~\cite{radford2022whisper} (narrative-driven only) measures word
error rate (WER) and speaker attribution.

\begin{table}[t]
    \centering
    \caption{\textbf{CineBench overview.} The tasks share 19 of 31 source scenes.
    The 54 core event groups comprise 82 semantic subevents.}
    \label{tab:cinebench_overview}
    \footnotesize
    \setlength{\tabcolsep}{0pt}
    \begin{tabular*}{\linewidth}{@{\extracolsep{\fill}}lrr@{}}
        \toprule
        Measure & Shot-specified & Narrative-driven \\
        \midrule
        Scenes & 30 & 20 \\
        Source films & 14 & 11 \\
        Mean scene duration (s) & 94.7 & 96.0 \\
        Required events & 1,232 actions & 54 groups \\
        Order constraints & 66 & 47 \\
        Required atomic states & 1,544 & 57 \\
        Persistence obligations & 59 & 17 \\
        Scenes with persistence checks & 14 & 10 \\
        \bottomrule
    \end{tabular*}
\end{table}

\begin{table*}[t]
    \centering
    \caption{\textbf{Results on the shot-specified task}, averaged over
    scenes. Aest./Imag.: aesthetic/imaging quality. Char./Obj./Env.:
    character/object/environment consistency, completeness times the mean of
    intra- and inter-shot similarity. Global/Single-shot: alignment
    of the whole video/each shot. EC, TD, STA, SP, SVI: see
    \cref{sec:benchmark_metrics}. Best in \textbf{bold}, second
    \underline{underlined}, decided at four decimals. Supplementary
    \cref{sec:supp_results} reports all metrics.}
    \label{tab:main_results_shot}
    \footnotesize
    \setlength{\tabcolsep}{0pt}
    \begin{tabular*}{\linewidth}{@{\extracolsep{\fill}}l cc ccc cc cc ccc@{}}
        \toprule
        & \multicolumn{2}{c}{Visual quality} & \multicolumn{3}{c}{Visual consistency} & \multicolumn{2}{c}{Event fidelity} & \multicolumn{3}{c}{State consistency} & \multicolumn{2}{c}{Text-video alignment} \\
        \cmidrule(lr){2-3}\cmidrule(lr){4-6}\cmidrule(lr){7-8}\cmidrule(lr){9-11}\cmidrule(l){12-13}
        Method & Aest.$\uparrow$ & Imag.$\uparrow$ & Char.$\uparrow$ & Obj.$\uparrow$ & Env.$\uparrow$ & EC$\uparrow$ & TD$\uparrow$ & STA$\uparrow$ & SP$\uparrow$ & SVI$\downarrow$ & Global$\uparrow$ & Single-shot$\uparrow$ \\
        \midrule
        StoryMem~\cite{zhang2025storymem} & \underline{0.570} & \underline{0.696} & \underline{0.655} & \underline{0.714} & \underline{0.912} & \underline{0.758} & \underline{0.544} & \underline{0.517} & \underline{0.326} & 0.033 & 0.2507 & 0.2332 \\
        HoloCine~\cite{meng2025holocine} & 0.550 & 0.584 & 0.604 & 0.701 & 0.904 & 0.746 & 0.416 & 0.392 & 0.203 & \underline{0.024} & \textbf{0.2622} & \underline{0.2333} \\
        Ours & \textbf{0.595} & \textbf{0.723} & \textbf{0.772} & \textbf{0.773} & \textbf{0.941} & \textbf{0.916} & \textbf{0.844} & \textbf{0.658} & \textbf{0.571} & \textbf{0.007} & \underline{0.2617} & \textbf{0.2391} \\
        \bottomrule
    \end{tabular*}
\end{table*}

\begin{table*}[t]
    \centering
    \caption{\textbf{Results on the narrative-driven task.} Verified speaker
    attribution (Spk.) is aggregated over all generated dialogue turns.
    Other metrics are averaged over applicable scenes. Scores are not
    directly comparable with those in \cref{tab:main_results_shot}.
    Visual metrics are defined as in \cref{tab:main_results_shot}.
    \cref{sec:benchmark_metrics} defines EC, EO, CC, STA, SP, and SVI.
    NC denotes narrative coherence (0 to 5) and WER denotes word error rate.
    \textbf{Bold} and \underline{underlining} indicate the best and second
    best scores, respectively, based on four decimal places.}
    \label{tab:main_results_narr}
    \footnotesize
    \setlength{\tabcolsep}{0pt}
    \begin{tabular*}{\linewidth}{@{\extracolsep{\fill}}l cc ccc ccc ccc c cc@{}}
        \toprule
        & \multicolumn{2}{c}{Visual quality} & \multicolumn{3}{c}{Visual consistency} & \multicolumn{3}{c}{Event fidelity} & \multicolumn{3}{c}{State consistency} & \multicolumn{1}{c}{Narrative} & \multicolumn{2}{c}{Dialogue} \\
        \cmidrule(lr){2-3}\cmidrule(lr){4-6}\cmidrule(lr){7-9}\cmidrule(lr){10-12}\cmidrule(lr){13-13}\cmidrule(l){14-15}
        Method & Aest.$\uparrow$ & Imag.$\uparrow$ & Char.$\uparrow$ & Obj.$\uparrow$ & Env.$\uparrow$ & EC$\uparrow$ & EO$\uparrow$ & CC$\uparrow$ & STA$\uparrow$ & SP$\uparrow$ & SVI$\downarrow$ & NC$\uparrow$ & WER$\downarrow$ & Spk.$\uparrow$ \\
        \midrule
        ViMax~\cite{vimax2026} & 0.594 & \underline{0.721} & 0.794 & \underline{0.865} & 0.946 & 0.652 & \underline{0.709} & \underline{0.700} & \underline{0.531} & 0.225 & \textbf{0.000} & \underline{4.10} & \textbf{0.073} & 0.073 \\
        MovieAgent~\cite{wu2025movieagent} & \textbf{0.605} & 0.720 & 0.772 & 0.862 & 0.946 & 0.628 & 0.518 & 0.500 & 0.391 & 0.183 & 0.014 & 3.70 & 0.216 & \underline{0.081} \\
        CineCrew~\cite{chen2026cinecrew} & \underline{0.602} & 0.712 & \underline{0.798} & 0.848 & \textbf{0.953} & \underline{0.703} & 0.683 & 0.600 & 0.480 & \underline{0.367} & 0.032 & 3.90 & 0.800 & 0.061 \\
        Ours & 0.599 & \textbf{0.736} & \textbf{0.800} & \textbf{0.892} & \underline{0.949} & \textbf{0.938} & \textbf{0.880} & \textbf{0.900} & \textbf{0.697} & \textbf{0.492} & \textbf{0.000} & \textbf{4.80} & \underline{0.096} & \textbf{0.209} \\
        \bottomrule
    \end{tabular*}
\end{table*}

The other three measure narrative consistency, such as whether a trunk
closed in one shot stays closed in the next, which appearance similarity
alone cannot reliably detect.
(5)~\textbf{Event fidelity} comprises event completion (EC), which credits
each required event as completed, partial, or missing (1, 0.5, 0). The
shot-specified task adds temporal dependency (TD), the fraction of required
temporal and enabling dependencies satisfied. The narrative-driven task adds
event order (EO), the fraction of order constraints whose endpoints are
localized and correctly ordered, and causal consistency (CC), which checks
that the state an enabling relation requires holds when the dependent event
begins. (6)~\textbf{State consistency} measures the effects of events
(\cref{fig:state_cases}). State transition accuracy (STA) measures the
fraction of required states established through valid transitions.
State persistence (SP) assigns equal weight to the early and late halves of
the required holding interval, with 0.5 credit for each half in which
the established state is verified.
An unestablished state receives zero credit. State violation
incidence (SVI) measures the fraction of all required states with a
confirmed illegal change. Failure to establish a state alone does not
constitute a violation, so we interpret SVI jointly with STA and SP.
(7)~\textbf{Narrative coherence} (NC, narrative-driven only) rates how
easily the scene can be followed on a scale from 0 to 5.

GPT-6 Astra serves as both the internal reviewer for CineDirector and
the evaluator of event and state requirements. In a separate context,
the evaluator samples frames independently from each final video under
a common observation budget and cites frames for each verified
requirement. It has no access to generation plans, memory, internal
reviews, or method identity.
Supplementary \cref{sec:supp_metrics} details the metrics.

\section{Experiments}
\label{sec:experiments}

\begin{figure*}[t]
    \centering
    \includegraphics[width=\linewidth]{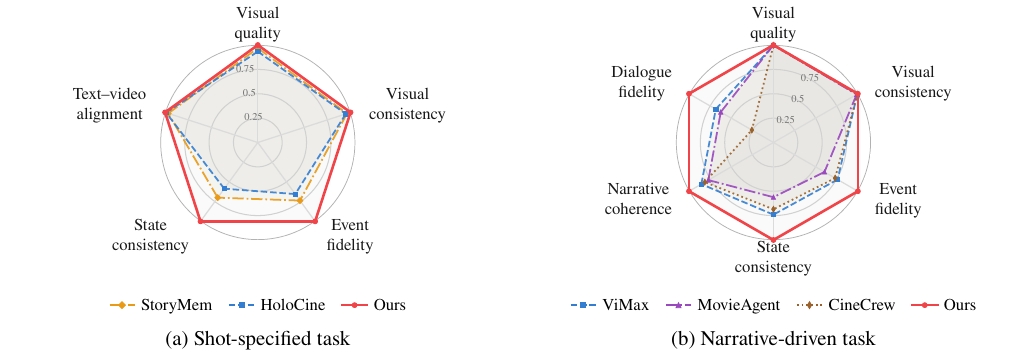}
    \caption{\textbf{Scores of each system by metric family} on (a)~the
    shot-specified and (b)~the narrative-driven task, one axis per family of
    \cref{tab:main_results_shot,tab:main_results_narr}. Each axis is
    relative to the best system, so the outer ring marks the best, and
    axes are linear from 0 at the centre to 1 at the outer ring.}
    \label{fig:radar}
\end{figure*}

\subsection{Setup}
\label{sec:exp_setup}

\noindent\textbf{Implementation.}
Every system receives only the public text input of a task
(\cref{sec:benchmark_construction}) and generates one video per scene. All videos are scored against
the frozen ground truth of \cref{sec:benchmark_gt} with the same evaluators.
\cref{tab:toolset} lists the models CineDirector calls.
All experiments are run on 8 NVIDIA A800 GPUs.

\noindent\textbf{Baselines.}
\textbf{(1) Shot-specified task.} This task fixes the shot list, so we compare with multi-shot
video generators, choosing one representative of each of their two main designs.
\textbf{StoryMem}~\cite{zhang2025storymem} generates shots one at a time, conditioning
each on a memory of keyframes from the shots already generated.
\textbf{HoloCine}~\cite{meng2025holocine} is an end-to-end model that generates the
shots of a sequence jointly. \textbf{(2) Narrative-driven task.} This task requires a system to
design its own shots, so we compare with agentic systems that plan the scene
before rendering it. \textbf{MovieAgent}~\cite{wu2025movieagent} plans hierarchically
with multi-agent chain-of-thought reasoning. \textbf{ViMax}~\cite{vimax2026} adds
visual dependency tracking and selects generated candidates with an
MLLM judge. \textbf{CineCrew}~\cite{chen2026cinecrew} also critiques and
repairs each generated clip. For the shot-specified task, StoryMem and
HoloCine retain their released backbones. For the narrative-driven task,
all four systems use the same planning, image, and video models.
Supplementary \cref{sec:supp_baselines} gives further details of the baselines.

\subsection{Main Results}
\label{sec:exp_results}

\noindent\textbf{Shot-specified task.}
On the shot-specified task, \cref{tab:main_results_shot} shows that the largest margins
are on event fidelity and state consistency. EC reaches 0.916 and TD 0.844,
against at most 0.758 and 0.544. STA rises from 0.517 for the strongest
baseline to 0.658, and SVI falls from 0.024 to 0.007. CineDirector
establishes more required states per scene
(33.2 against 27.3 and 20.3) and breaks fewer of them.
StoryMem and HoloCine later break 3.2\% and 3.1\% of
the states they establish, respectively, compared with
0.6\% for CineDirector (Supplementary \cref{sec:supp_results}). Both baselines render
the given shot list directly, so a partly realized action becomes the starting
point of the next shot, whereas CineDirector accepts a unit only when review
verifies new progress and keeps the rest of the action pending.
CineDirector also scores highest on both visual-quality metrics, on all
three entity types (characters 0.772 against 0.655) and on single-shot
alignment, and comes within 0.001 of the best scene-level alignment.
\cref{fig:radar}(a) summarizes these results by family.

\noindent\textbf{Narrative-driven task.}
On the narrative-driven task, \cref{tab:main_results_narr} shows that CineDirector
leads on event fidelity, STA, and SP, raising EC from 0.703 to 0.938.
CineCrew, the strongest baseline on EC, also reviews each clip, but what an
accepted clip leaves unfinished is assumed done by later shots.
CineDirector matches the baselines in visual quality, and \cref{fig:teaser}
shows the gap in EC on the farewell scene. Narrative coherence also ranks
CineDirector first (4.80 against at most 4.10). On dialogue, its word error rate is
second lowest (0.096 against 0.073 for ViMax). CineDirector also achieves the
highest verified speaker attribution rate (0.209 against at most 0.081).
Supplementary \cref{sec:supp_results,sec:supp_qualitative} give
further quantitative and qualitative results.

\noindent\textbf{Model calls.}
Iterative review and repair introduce additional model calls and video generation
overhead. We report per-scene model call counts and video inference time in the
supplementary material.

\subsection{Ablation Study}
\label{sec:exp_ablation}

\begin{table}[t]
    \centering
    \caption{\textbf{Ablation} on 15 randomly sampled scenes of the narrative-driven task,
    averaged over the scenes in which each metric applies. Each variant
    removes one mechanism of \cref{sec:method}. Best in \textbf{bold}.}
    \label{tab:ablation}
    \footnotesize
    \setlength{\tabcolsep}{2.2pt}
    \begin{tabular}{@{}l ccc ccc@{}}
        \toprule
        Variant & EC$\uparrow$ & EO$\uparrow$ & CC$\uparrow$ & STA$\uparrow$ & SP$\uparrow$ & SVI$\downarrow$ \\
        \midrule
        Full CineDirector & \textbf{0.938} & \textbf{0.850} & \textbf{0.938} & \textbf{0.710} & \textbf{0.492} & \textbf{0.000} \\
        \quad w/o Obs.-Grounded Memory & 0.910 & 0.771 & 0.750 & 0.651 & 0.308 & 0.018 \\
        \quad w/o Local Repair & 0.904 & \textbf{0.850} & 0.813 & 0.691 & 0.333 & \textbf{0.000} \\
        \quad w/o Unit Layer & 0.831 & 0.750 & \textbf{0.938} & 0.706 & 0.383 & 0.006 \\
        \quad w/o Shot Revision & 0.920 & 0.843 & 0.875 & 0.646 & 0.367 & \textbf{0.000} \\
        \bottomrule
    \end{tabular}
\end{table}

Each variant in \cref{tab:ablation} removes one mechanism from the full
system and keeps the backbone and the review of each unit.
\emph{W/o Obs.-Grounded Memory} writes $S_k$, $C_k$, and $D_k$ from the plan
of an accepted unit instead of from its observations. \emph{W/o Local
Repair} commits the first candidate of each unit without repair.
\emph{W/o Unit Layer} generates and accepts each shot as a whole.
\emph{W/o Shot Revision} freezes the initial shot layer. Supplementary
\cref{sec:supp_ablation} gives further details of the variants.

No variant exceeds the full system on any metric, and each removal costs a
different part of the scene. Removing observation-grounded memory causes the
largest drops in SP and CC (37\% and 20\%), and it yields the highest
SVI (0.018), because later units are conditioned on
planned states that the video may not show, so a break goes undetected.
Removing the unit layer causes the largest drops in EC and EO ($-$11\% and
$-$12\%) while
leaving CC and STA nearly unchanged, since a partly realized shot is rejected
as a whole instead of being continued by later units. Accepting the first
candidate leaves EO unchanged but lowers CC by 13\% and SP by 32\%, as clips
that complete an event can still render its effects imprecisely. Freezing the
shot layer barely affects events (EC and EO within 2\%) but causes the largest
drop in STA (9\%) and lowers SP by 25\%, because an effect left unrealized in its shot can no longer be
staged in a later one.
These results indicate complementary contributions: observation-grounded
memory supports SP and CC, the unit layer supports EC and EO, and shot
revision supports STA.

\section{Conclusion}
\label{sec:conclusion}

We have argued that a multi-shot scene keeps narrative consistency only if
generation advances on what the video shows rather than on what the plan
intended. CineDirector writes into memory only the effects that review
verifies in the generated video, and it plans events, shots, and generation
units separately, so that partial progress can be kept without being recorded
as complete. Removing observation-grounded memory causes the largest drops in
SP and CC, while removing the unit layer most severely affects EC and EO.
Freezing the shot plan leads to the largest decrease in STA.
CineBench measures the consequence by scoring each task only on
what its input specifies and by reporting state transition, persistence, and
violation alongside appearance. Grounding narrative progression in observation turns
review from a repair step into the source of narrative state, so every later
shot inherits a story that has actually unfolded on screen.

\section*{LLM Usage Statement}
\label{sec:llm_usage}

Generative models are components of the method and the benchmark, used without
training or fine-tuning. In CineDirector (\cref{sec:method}), GPT-6 Astra plans
the scene and reviews each generated unit, MiniMax H3 generates the video, and
GPT Image 2.5 Sunburst generates the reference images. In CineBench
(\cref{sec:benchmark}), GPT-6 Astra, Claude Opus 5.5, and Gemini 4 Argon
independently review a candidate ground truth. A separate GPT-6 Astra judge
adjudicates their reviews, with unresolved substantive disagreements referred
to a human annotator. The ground truth was frozen before scoring.
GPT-6 Astra then checks the requirements, and GPT-6.1
Sol~\cite{openai2026gpt61sol} rates narrative coherence. Claude Code and Codex
wrote and debugged the code from the authors' specifications, launched
supervised runs, and edited the English and LaTeX of this paper. They did not
contribute the ideas, designs, or analysis.
The authors reviewed all outputs and take full responsibility for the paper.

{
    \small
    \bibliographystyle{ieeenat_fullname}
    \bibliography{main}

@String(CVPR= {IEEE Conf. Comput. Vis. Pattern Recog.})

@String(ICCV= {Int. Conf. Comput. Vis.})

@String(ECCV= {Eur. Conf. Comput. Vis.})

@String(ICASSP=	{ICASSP})

@String(ICLR = {Int. Conf. Learn. Represent.})

@String(CVPR  = {CVPR})

@String(ICCV  = {ICCV})

@String(ECCV  = {ECCV})

@String(ICLR  = {ICLR})

@misc{li2026videogenagent,
  title = {{VideoGen-Agent}: Reinforcing Video Generation Agents},
  author = {Binxu Li and Haoyi Duan and Yuhui Zhang and Yaohui Zhang and
            Zihao Lin and Kaituo Feng and Hui Yuan and Suozhi Huang and
            Xiangyi Li and Yu Li and Chunyuan Li and Mengdi Wang and Shilong Liu},
  year = {2026},
  eprint = {2609.24997},
  archivePrefix = {arXiv},
  note = {Version 3}
}

@article{zhang2025storymem,
  title   = {{StoryMem}: Multi-shot Long Video Storytelling with Memory},
  author  = {Zhang, Kaiwen and Jiang, Liming and Wang, Angtian and Fang, Jacob Zhiyuan and Zhi, Tiancheng and Yan, Qing and Kang, Hao and Lu, Xin and Pan, Xingang},
  journal = {arXiv preprint arXiv:2512.19539},
  year    = {2025}
}

@article{meng2025holocine,
  title   = {{HoloCine}: Holistic Generation of Cinematic Multi-Shot Long Video Narratives},
  author  = {Meng, Yihao and Ouyang, Hao and Yu, Yue and Wang, Qiuyu and Wang, Wen and Cheng, Ka Leong and Wang, Hanlin and Li, Yixuan and Chen, Cheng and Zeng, Yanhong and Shen, Yujun and Qu, Huamin},
  journal = {arXiv preprint arXiv:2510.20822},
  year    = {2025}
}

@misc{wu2025movieagent,
  title         = {Automated Movie Generation via Multi-Agent {CoT} Planning},
  author        = {Wu, Weijia and Zhu, Zeyu and Shou, Mike Zheng},
  year          = {2025},
  eprint        = {2503.07314},
  archivePrefix = {arXiv},
  primaryClass  = {cs.CV}
}

@inproceedings{chen2026cinecrew,
  title     = {Better Call {CineCrew}: Consistent Ultra-Long Narrative-to-Film Generation},
  author    = {Chen, Jiaben and Dong, Sixun and Zhou, Qinhong and Ma, Raine and Dou, Zhiyang and Matusik, Wojciech and Gan, Chuang},
  booktitle = {ECCV},
  year      = {2026}
}

@misc{vimax2026,
  title         = {{ViMax}: Agentic Video Generation},
  author        = {Huang, Lingxuan and He, Sizhe and Zhou, Hengji and Nie, Liqiang and Xia, Lianghao and Huang, Chao},
  year          = {2026},
  eprint        = {2606.07649},
  archivePrefix = {arXiv}
}

@inproceedings{deng2019arcface,
  title     = {{ArcFace}: Additive Angular Margin Loss for Deep Face Recognition},
  author    = {Deng, Jiankang and Guo, Jia and Xue, Niannan and Zafeiriou, Stefanos},
  booktitle = {CVPR},
  year      = {2019}
}

@article{oquab2023dinov2,
  title   = {{DINOv2}: Learning Robust Visual Features without Supervision},
  author  = {Oquab, Maxime and Darcet, Timoth{\'e}e and Moutakanni, Th{\'e}o and Vo, Huy and Szafraniec, Marc and Khalidov, Vasil and others},
  journal = {arXiv preprint arXiv:2304.07193},
  year    = {2023}
}

@article{radford2021clip,
  title   = {Learning Transferable Visual Models From Natural Language Supervision},
  author  = {Radford, Alec and Kim, Jong Wook and Hallacy, Chris and Ramesh, Aditya and Goh, Gabriel and Agarwal, Sandhini and Sastry, Girish and Askell, Amanda and Mishkin, Pamela and Clark, Jack and Krueger, Gretchen and Sutskever, Ilya},
  journal = {arXiv preprint arXiv:2103.00020},
  year    = {2021}
}

@inproceedings{schuhmann2022laion,
  title     = {{LAION-5B}: An Open Large-Scale Dataset for Training Next Generation Image-Text Models},
  author    = {Schuhmann, Christoph and Beaumont, Romain and Vencu, Richard and Gordon, Cade and Wightman, Ross and Cherti, Mehdi and Coombes, Theo and Katta, Aarush and Mullis, Clayton and Wortsman, Mitchell and Schramowski, Patrick and Kundurthy, Srivatsa and Crowson, Katherine and Schmidt, Ludwig and others},
  booktitle = {NeurIPS},
  year      = {2022}
}

@inproceedings{huang2024vbench,
  title     = {{VBench}: Comprehensive Benchmark Suite for Video Generative Models},
  author    = {Huang, Ziqi and He, Yinan and Yu, Jiashuo and Zhang, Fan and Si, Chenyang and Jiang, Yuming and Zhang, Yuanhan and Wu, Tianxing and Jin, Qingyang and Chanpaisit, Nattapol and Wang, Yaohui and Chen, Xinyuan and Wang, Limin and Lin, Dahua and others},
  booktitle = {CVPR},
  year      = {2024}
}

@inproceedings{ke2021musiq,
  title     = {{MUSIQ}: Multi-scale Image Quality Transformer},
  author    = {Ke, Junjie and Wang, Qifei and Wang, Yilin and Milanfar, Peyman and Yang, Feng},
  booktitle = {ICCV},
  year      = {2021}
}

@article{radford2022whisper,
  title   = {Robust Speech Recognition via Large-Scale Weak Supervision},
  author  = {Radford, Alec and Kim, Jong Wook and Xu, Tao and Brockman, Greg and McLeavey, Christine and Sutskever, Ilya},
  journal = {arXiv preprint arXiv:2212.04356},
  year    = {2022}
}

@article{xu2025qwenomni,
  title   = {{Qwen2.5-Omni} Technical Report},
  author  = {Xu, Jin and Guo, Zhifang and He, Jinzheng and Hu, Hangrui and He, Ting and Bai, Shuai and Chen, Keqin and Wang, Jialin and Fan, Yang and Dang, Kai and Zhang, Bin and Wang, Xiong and Chu, Yunfei and Lin, Junyang},
  journal = {arXiv preprint arXiv:2503.20215},
  year    = {2025}
}

@inproceedings{wu2023clap,
  title     = {Large-Scale Contrastive Language-Audio Pretraining with Feature Fusion and Keyword-to-Caption Augmentation},
  author    = {Wu, Yusong and Chen, Ke and Zhang, Tianyu and Hui, Yuchen and Berg-Kirkpatrick, Taylor and Dubnov, Shlomo},
  booktitle = {ICASSP},
  year      = {2023}
}

@inproceedings{zhou2024storydiffusion,
  title   = {{StoryDiffusion}: Consistent Self-Attention for Long-Range Image and Video Generation},
  author  = {Zhou, Yupeng and Zhou, Daquan and Cheng, Ming-Ming and Feng, Jiashi and Hou, Qibin},
  booktitle = {NeurIPS},
  year    = {2024}
}

@article{oh2023mevg,
  title   = {{MEVG}: Multi-event Video Generation with Text-to-Video Models},
  author  = {Oh, Gyeongrok and Jeong, Jaehwan and Kim, Sieun and Byeon, Wonmin and Kim, Jinkyu and Kim, Sungwoong and Kim, Sangpil},
  journal = {arXiv preprint arXiv:2312.04086},
  year    = {2023}
}

@article{guo2025lct,
  title   = {Long Context Tuning for Video Generation},
  author  = {Guo, Yuwei and Yang, Ceyuan and Yang, Ziyan and Ma, Zhibei and Lin, Zhijie and Yang, Zhenheng and Lin, Dahua and Jiang, Lu},
  journal = {arXiv preprint arXiv:2503.10589},
  year    = {2025}
}

@article{kara2025shotadapter,
  title   = {{ShotAdapter}: Text-to-Multi-Shot Video Generation with Diffusion Models},
  author  = {Kara, Ozgur and Singh, Krishna Kumar and Liu, Feng and Ceylan, Duygu and Rehg, James M. and Hinz, Tobias},
  journal = {arXiv preprint arXiv:2505.07652},
  year    = {2025}
}

@article{cai2025moc,
  title   = {Mixture of Contexts for Long Video Generation},
  author  = {Cai, Shengqu and Yang, Ceyuan and Zhang, Lvmin and Guo, Yuwei and Xiao, Junfei and Yang, Ziyan and Xu, Yinghao and Yang, Zhenheng and Yuille, Alan and Guibas, Leonidas and Agrawala, Maneesh and Jiang, Lu and Wetzstein, Gordon},
  journal = {arXiv preprint arXiv:2508.21058},
  year    = {2025}
}

@article{he2025cut2next,
  title   = {{Cut2Next}: Generating Next Shot via In-Context Tuning},
  author  = {He, Jingwen and Liu, Hongbo and Li, Jiajun and Huang, Ziqi and Qiao, Yu and Ouyang, Wanli and Liu, Ziwei},
  journal = {arXiv preprint arXiv:2508.08244},
  year    = {2025}
}

@article{xiao2025captaincinema,
  title   = {Captain Cinema: Towards Short Movie Generation},
  author  = {Xiao, Junfei and Yang, Ceyuan and Zhang, Lvmin and Cai, Shengqu and Zhao, Yang and Guo, Yuwei and Wetzstein, Gordon and Agrawala, Maneesh and Yuille, Alan and Jiang, Lu},
  journal = {arXiv preprint arXiv:2507.18634},
  year    = {2025}
}

@article{lin2023videodirectorgpt,
  title   = {{VideoDirectorGPT}: Consistent Multi-scene Video Generation via {LLM}-Guided Planning},
  author  = {Lin, Han and Zala, Abhay and Cho, Jaemin and Bansal, Mohit},
  journal = {arXiv preprint arXiv:2309.15091},
  year    = {2023}
}

@article{long2024videostudio,
  title   = {{VideoStudio}: Generating Consistent-Content and Multi-Scene Videos},
  author  = {Long, Fuchen and Qiu, Zhaofan and Yao, Ting and Mei, Tao},
  journal = {arXiv preprint arXiv:2401.01256},
  year    = {2024}
}

@article{wang2024dreamrunner,
  title   = {{DreamRunner}: Fine-Grained Compositional Story-to-Video Generation with Retrieval-Augmented Motion Adaptation},
  author  = {Wang, Zun and Li, Jialu and Lin, Han and Yoon, Jaehong and Bansal, Mohit},
  journal = {arXiv preprint arXiv:2411.16657},
  year    = {2024}
}

@article{zheng2024vgot,
  title   = {{VideoGen-of-Thought}: Step-by-step Generating Multi-shot Video with Minimal Manual Intervention},
  author  = {Zheng, Mingzhe and Xu, Yongqi and Huang, Haojian and Ma, Xuran and Liu, Yexin and Shu, Wenjie and Pang, Yatian and Tang, Feilong and Chen, Qifeng and Yang, Harry and Lim, Ser-Nam},
  journal = {arXiv preprint arXiv:2412.02259},
  year    = {2024}
}

@article{li2024animdirector,
  title   = {{Anim-Director}: A Large Multimodal Model Powered Agent for Controllable Animation Video Generation},
  author  = {Li, Yunxin and Shi, Haoyuan and Hu, Baotian and Wang, Longyue and Zhu, Jiashun and Xu, Jinyi and Zhao, Zhen and Zhang, Min},
  journal = {arXiv preprint arXiv:2408.09787},
  year    = {2024}
}

@article{xu2025filmagent,
  title   = {{FilmAgent}: A Multi-Agent Framework for End-to-End Film Automation in Virtual {3D} Spaces},
  author  = {Xu, Zhenran and Wang, Longyue and Wang, Jifang and Li, Zhouyi and Shi, Senbao and Yang, Xue and Wang, Yiyu and Hu, Baotian and Yu, Jun and Zhang, Min},
  journal = {arXiv preprint arXiv:2501.12909},
  year    = {2025}
}

@article{lee2024videorepair,
  title   = {Self-Correcting Text-to-Video Generation with Misalignment Detection and Localized Refinement},
  author  = {Lee, Daeun and Yoon, Jaehong and Cho, Jaemin and Bansal, Mohit},
  journal = {arXiv preprint arXiv:2411.15115},
  year    = {2024}
}

@inproceedings{park2023generativeagents,
  title     = {Generative Agents: Interactive Simulacra of Human Behavior},
  author    = {Park, Joon Sung and O'Brien, Joseph C. and Cai, Carrie J. and Morris, Meredith Ringel and Liang, Percy and Bernstein, Michael S.},
  booktitle = {UIST},
  year      = {2023}
}

@inproceedings{shinn2023reflexion,
  title     = {Reflexion: Language Agents with Verbal Reinforcement Learning},
  author    = {Shinn, Noah and Cassano, Federico and Berman, Edward and Gopinath, Ashwin and Narasimhan, Karthik and Yao, Shunyu},
  booktitle = {NeurIPS},
  year      = {2023}
}

@article{liu2023evalcrafter,
  title   = {{EvalCrafter}: Benchmarking and Evaluating Large Video Generation Models},
  author  = {Liu, Yaofang and Cun, Xiaodong and Liu, Xuebo and Wang, Xintao and Zhang, Yong and Chen, Haoxin and Liu, Yang and Zeng, Tieyong and Chan, Raymond and Shan, Ying},
  journal = {arXiv preprint arXiv:2310.11440},
  year    = {2023}
}

@article{zheng2025vbench2,
  title   = {{VBench-2.0}: Advancing Video Generation Benchmark Suite for Intrinsic Faithfulness},
  author  = {Zheng, Dian and Huang, Ziqi and Liu, Hongbo and Zou, Kai and He, Yinan and Zhang, Fan and Gu, Lulu and Zhang, Yuanhan and He, Jingwen and Zheng, Wei-Shi and Qiao, Yu and Liu, Ziwei},
  journal = {arXiv preprint arXiv:2503.21755},
  year    = {2025}
}

@article{sun2024t2vcompbench,
  title   = {{T2V-CompBench}: A Comprehensive Benchmark for Compositional Text-to-video Generation},
  author  = {Sun, Kaiyue and Huang, Kaiyi and Liu, Xian and Wu, Yue and Xu, Zihan and Li, Zhenguo and Liu, Xihui},
  journal = {arXiv preprint arXiv:2407.14505},
  year    = {2024}
}

@article{feng2024tcbench,
  title   = {{TC-Bench}: Benchmarking Temporal Compositionality in Text-to-Video and Image-to-Video Generation},
  author  = {Feng, Weixi and Li, Jiachen and Saxon, Michael and Fu, Tsu-jui and Chen, Wenhu and Wang, William Yang},
  journal = {arXiv preprint arXiv:2406.08656},
  year    = {2024}
}

@article{wang2024storyeval,
  title   = {Is Your World Simulator a Good Story Presenter? {A} Consecutive Events-Based Benchmark for Future Long Video Generation},
  author  = {Wang, Yiping and He, Xuehai and Wang, Kuan and Ma, Luyao and Yang, Jianwei and Wang, Shuohang and Du, Simon Shaolei and Shen, Yelong},
  journal = {arXiv preprint arXiv:2412.16211},
  year    = {2024}
}

@article{zhuang2025vistorybench,
  title   = {{ViStoryBench}: Comprehensive Benchmark Suite for Story Visualization},
  author  = {Zhuang, Cailin and Huang, Ailin and Hu, Yaoqi and Wu, Jingwei and Cheng, Wei and Liao, Jiaqi and Wang, Hongyuan and Liao, Xinyao and Cai, Weiwei and Xu, Hengyuan and Zhang, Xuanyang and Zeng, Xianfang and Huang, Zhewei and Yu, Gang and Zhang, Chi},
  journal = {arXiv preprint arXiv:2505.24862},
  year    = {2025}
}

@article{wu2024moviebench,
  title   = {{MovieBench}: A Hierarchical Movie Level Dataset for Long Video Generation},
  author  = {Wu, Weijia and Liu, Mingyu and Zhu, Zeyu and Xia, Xi and Feng, Haoen and Wang, Wen and Lin, Kevin Qinghong and Shen, Chunhua and Shou, Mike Zheng},
  journal = {arXiv preprint arXiv:2411.15262},
  year    = {2024}
}

@misc{openai2026gpt6astra,
  title        = {{GPT-6 Astra}},
  author       = {{OpenAI}},
  howpublished = {\url{https://developers.openai.com/api/docs/models/gpt-6-astra}},
  year         = {2026},
  note         = {Accessed: 2026-11-10}
}

@misc{openai2026gpt61sol,
  title        = {{GPT-6.1 Sol}},
  author       = {{OpenAI}},
  howpublished = {\url{https://developers.openai.com/api/docs/models/gpt-6.1-sol}},
  year         = {2026},
  note         = {Accessed: 2026-11-16}
}

@misc{openai2026gptimage25sunburst,
  title        = {{GPT Image 2.5 Sunburst}},
  author       = {{OpenAI}},
  howpublished = {\url{https://developers.openai.com/api/docs/models/gpt-image-2.5-sunburst}},
  year         = {2026},
  note         = {Accessed: 2026-11-10}
}

@misc{minimax2026h3,
  title        = {{MiniMax H3}: An Open Model Breaking the Boundaries Between Tasks and Modalities},
  author       = {{MiniMax}},
  howpublished = {\url{https://www.minimax.io/blog/minimax-h3}},
  year         = {2026},
  note         = {Accessed: 2026-11-10}
}

@misc{anthropic2026opus55,
  title        = {Introducing {Claude Opus 5.5}},
  author       = {{Anthropic}},
  howpublished = {\url{https://www.anthropic.com/news/claude-opus-5-5}},
  year         = {2026},
  note         = {Accessed: 2026-11-10}
}

@misc{google2026gemini4argon,
  title        = {{Gemini 4 Argon}},
  author       = {{Google}},
  howpublished = {\url{https://ai.google.dev/gemini-api/docs/models/gemini-4-argon}},
  year         = {2026},
  note         = {Accessed: 2026-11-10}
}

@misc{castellano2026pyscenedetect,
  title        = {{PySceneDetect}},
  author       = {Castellano, Brandon},
  howpublished = {\url{https://github.com/Breakthrough/PySceneDetect}},
  year         = {2026},
  note         = {Accessed: 2026-11-10}
}

@inproceedings{li2023amt,
  title     = {{AMT}: All-Pairs Multi-Field Transforms for Efficient Frame Interpolation},
  author    = {Li, Zhen and Zhu, Zuo-Liang and Han, Ling-Hao and Hou, Qibin and Guo, Chun-Le and Cheng, Ming-Ming},
  booktitle = {CVPR},
  year      = {2023}
}

@inproceedings{fang2020spaq,
  title     = {Perceptual Quality Assessment of Smartphone Photography},
  author    = {Fang, Yuming and Zhu, Hanwei and Zeng, Yan and Ma, Kede and Wang, Zhou},
  booktitle = {CVPR},
  year      = {2020}
}

@article{yin2026evostate,
  title   = {{EvoState}: Closed-Loop Visual State Management for Long-Form Video Generation},
  author  = {Yin, Xinlei and Peng, Xiulian and Li, Xiao and Xiong, Zhiwei and Lu, Yan},
  journal = {arXiv preprint arXiv:2606.16184},
  year    = {2026}
}

@inproceedings{an2026onestory,
  title     = {{OneStory}: Coherent Multi-Shot Video Generation with Adaptive Memory},
  author    = {An, Zhaochong and Jia, Menglin and Qiu, Haonan and Zhou, Zijian and Huang, Xiaoke and Liu, Zhiheng and Ren, Weiming and Kahatapitiya, Kumara and Liu, Ding and He, Sen and Zhang, Chenyang and Xiang, Tao and Yang, Fanny and Belongie, Serge and Xie, Tian},
  booktitle = {CVPR},
  year      = {2026}
}

@inproceedings{wang2026multishotmaster,
  title     = {{MultiShotMaster}: A Controllable Multi-Shot Video Generation Framework},
  author    = {Wang, Qinghe and Shi, Xiaoyu and Li, Baolu and Bian, Weikang and Liu, Quande and Lu, Huchuan and Wang, Xintao and Wan, Pengfei and Gai, Kun and Jia, Xu},
  booktitle = {CVPR},
  year      = {2026}
}

@inproceedings{zhang2026stage,
  title     = {{STAGE}: Storyboard-Anchored Generation for Cinematic Multi-shot Narrative},
  author    = {Zhang, Peixuan and Jia, Zijian and Liu, Kaiqi and Weng, Shuchen and Li, Si and Shi, Boxin},
  booktitle = {CVPR},
  year      = {2026}
}

@inproceedings{jia2026moga,
  title     = {{MoGA}: Mixture-of-Groups Attention for End-to-End Long Video Generation},
  author    = {Jia, Weinan and Lu, Yuning and Huang, Mengqi and Wang, Hualiang and Huang, Binyuan and Chen, Nan and Liu, Mu and Jiang, Jidong and Mao, Zhendong},
  booktitle = {ICLR},
  year      = {2026}
}

@inproceedings{zhuang2024vlogger,
  title     = {{Vlogger}: Make Your Dream A Vlog},
  author    = {Zhuang, Shaobin and Li, Kunchang and Chen, Xinyuan and Wang, Yaohui and Liu, Ziwei and Qiao, Yu and Wang, Yali},
  booktitle = {CVPR},
  year      = {2024}
}

@article{hu2024storyagent,
  title   = {{StoryAgent}: Customized Storytelling Video Generation via Multi-Agent Collaboration},
  author  = {Hu, Panwen and Jiang, Jin and Chen, Jianqi and Han, Mingfei and Liao, Shengcai and Chang, Xiaojun and Liang, Xiaodan},
  journal = {arXiv preprint arXiv:2411.04925},
  year    = {2024}
}

@article{xie2024dreamfactory,
  title   = {{DreamFactory}: Pioneering Multi-Scene Long Video Generation with a Multi-Agent Framework},
  author  = {Xie, Zhifei and Tang, Daniel and Tan, Dingwei and Klein, Jacques and Bissyand{\'e}, Tegawend{\'e} F. and Ezzini, Saad},
  journal = {arXiv preprint arXiv:2408.11788},
  year    = {2024}
}

@inproceedings{huang2026filmaster,
  title     = {{FilMaster}: Bridging Cinematic Principles and Generative {AI} for Automated Film Generation},
  author    = {Huang, Kaiyi and Huang, Yukun and Wang, Xintao and Lin, Zinan and Ning, Xuefei and Wan, Pengfei and Zhang, Di and Wang, Yu and Liu, Xihui},
  booktitle = {ICLR},
  year      = {2026}
}

@article{shi2025animaker,
  title   = {{AniMaker}: Multi-Agent Animated Storytelling with {MCTS}-Driven Clip Generation},
  author  = {Shi, Haoyuan and Li, Yunxin and Chen, Xinyu and Wang, Longyue and Hu, Baotian and Zhang, Min},
  journal = {arXiv preprint arXiv:2506.10540},
  year    = {2025}
}

@article{bansal2024videophy,
  title   = {{VideoPhy}: Evaluating Physical Commonsense for Video Generation},
  author  = {Bansal, Hritik and Lin, Zongyu and Xie, Tianyi and Zong, Zeshun and Yarom, Michal and Bitton, Yonatan and Jiang, Chenfanfu and Sun, Yizhou and Chang, Kai-Wei and Grover, Aditya},
  journal = {arXiv preprint arXiv:2406.03520},
  year    = {2024}
}

@article{wan2025wan,
  title   = {Wan: Open and Advanced Large-Scale Video Generative Models},
  author  = {{Team Wan} and Wang, Ang and Ai, Baole and Wen, Bin and Mao, Chaojie and Xie, Chen-Wei and others},
  journal = {arXiv preprint arXiv:2503.20314},
  year    = {2025}
}

@inproceedings{wang2024internvid,
  title     = {{InternVid}: A Large-scale Video-Text Dataset for Multimodal Understanding and Generation},
  author    = {Wang, Yi and He, Yinan and Li, Yizhuo and Li, Kunchang and Yu, Jiashuo and Ma, Xin and Li, Xinhao and Chen, Guo and Chen, Xinyuan and Wang, Yaohui and Luo, Ping and Liu, Ziwei and Wang, Yali and Wang, Limin and Qiao, Yu},
  booktitle = {ICLR},
  year      = {2024}
}
}

\clearpage
\renewcommand{\theHsection}{supp.\Alph{section}}
\renewcommand{\theHfigure}{supp.\arabic{figure}}
\renewcommand{\theHtable}{supp.\arabic{table}}
\renewcommand{\theHequation}{supp.\arabic{equation}}
\setcounter{dbltopnumber}{4}
\renewcommand{\dblfloatpagefraction}{0.65}
\setlength{\dblfloatsep}{9pt plus 2pt minus 2pt}
\setlength{\dbltextfloatsep}{11pt plus 2pt minus 2pt}
\setlength{\floatsep}{8pt plus 2pt minus 2pt}
\setlength{\textfloatsep}{11pt plus 2pt minus 2pt}
\maketitlesupplementary
\raggedbottom
\setcounter{section}{0}
\renewcommand{\thesection}{\Alph{section}}
\setcounter{figure}{0}
\renewcommand{\thefigure}{S\arabic{figure}}
\setcounter{table}{0}
\renewcommand{\thetable}{S\arabic{table}}
\setcounter{equation}{0}
\renewcommand{\theequation}{S\arabic{equation}}

\suppressfloats[t]
\section{Method Details}
\label{sec:supp_method}

\subsection{A Complete Scene}
\label{sec:supp_example}

\begin{figure*}[t]
\centering
\begin{tikzpicture}[
  x=1cm, y=1cm,
  declare function={timeline(\seconds)=15.2*\seconds/66.617;},
  lab/.style={font=\fontsize{8}{9.6}\selectfont\bfseries, anchor=east},
  tick/.style={font=\fontsize{6}{7.2}\selectfont, anchor=south, text=black!65},
  key/.style={font=\scriptsize, anchor=west, text=black},
]
\definecolor{donegreen}{HTML}{1C8C70}
\definecolor{updgreen}{HTML}{C6E2DB}
\definecolor{navy}{HTML}{1C3454}
\definecolor{stateblue}{HTML}{7FA6CF}
\definecolor{eventfill}{HTML}{E3EAF2}
\definecolor{unitfill}{HTML}{F3F3F5}
\tikzset{
  bar/.style={rounded corners=1.2pt, line width=0.5pt},
  shot/.style={bar, draw=black!45, fill=white},
  unit/.style={bar, draw=black!30, fill=unitfill},
  state/.style={bar, draw=stateblue, fill=white},
  updated/.style={bar, draw=stateblue, fill=updgreen},
  event/.style={bar, draw=navy!55, fill=eventfill},
}
\newcommand{\tbar}[5]{%
  \filldraw[#4] ({timeline(#1)+0.025},#3) rectangle ({timeline(#2)-0.025},#3+0.34);
  \node[font=\scriptsize, inner sep=1pt, anchor=base]
    at ({(timeline(#1)+timeline(#2))/2},#3+0.09) {#5};}
\newcommand{\tcheck}{%
  \fill[donegreen] (0,0) circle[radius=0.085];
  \draw[white, line width=0.55pt, line cap=round, line join=round]
    (-0.042,0.002) -- (-0.012,-0.032) -- (0.044,0.034);}
\newcommand{\tevent}[4]{%
  \filldraw[event] ({timeline(#1)+0.025},#3) rectangle ({timeline(#2)-0.025},#3+0.34);
  \node[font=\scriptsize, text=navy, inner sep=1pt, anchor=base]
    at ({(timeline(#1)+timeline(#2))/2-0.12},#3+0.09) {#4};
  \begin{scope}[shift={({timeline(#2)-0.17},#3+0.17)}]\tcheck\end{scope}}
\draw[black!45] (0,0) -- ({timeline(66.617)},0);
\foreach \seconds in {0,10,20,30,40,50,60} {
  \draw[black!45] ({timeline(\seconds)},0) -- ({timeline(\seconds)},0.06);
  \node[tick] at ({timeline(\seconds)},0.06) {\seconds};
}
\draw[black!45] ({timeline(66.617)},0) -- ({timeline(66.617)},0.06);
\node[tick] at ({timeline(66.617)},0.06) {66.6\,s};
\node[lab] at (-0.15,-0.33) {Shot};
\tbar{0}{28.114}{-0.50}{shot}{Shot 1: seated two-shot}
\tbar{28.114}{58.585}{-0.50}{shot}{Shot 2: over-the-shoulder / reverse shot}
\tbar{58.585}{66.617}{-0.50}{shot}{Shot 3: tent}
\node[lab] at (-0.15,-0.75) {Unit};
\tbar{0}{13.707}{-0.92}{unit}{U1 \fontsize{6}{7.2}\selectfont(ref)}
\tbar{13.707}{28.114}{-0.92}{unit}{U2 \fontsize{6}{7.2}\selectfont(frame)}
\tbar{28.114}{38.271}{-0.92}{unit}{U3 \fontsize{6}{7.2}\selectfont(frame)}
\tbar{38.271}{48.428}{-0.92}{unit}{U4 \fontsize{6}{7.2}\selectfont(frame)}
\tbar{48.428}{58.585}{-0.92}{unit}{U5 \fontsize{6}{7.2}\selectfont(frame)}
\tbar{58.585}{66.617}{-0.92}{unit}{U6 \fontsize{6}{7.2}\selectfont(ref)}
\node[lab] at (-0.15,-1.75) {State};
\draw[black!45, line width=0.5pt] (-0.015,-1.16) -- (-0.06,-1.16) -- (-0.06,-2.34) -- (-0.015,-2.34)
  (-0.06,-1.75) -- (-0.11,-1.75);
\tbar{0}{58.585}{-1.50}{state}
  {\textbf{curly-haired man:} unknown (not yet seen, never assumed inside or outside)}
\tbar{58.585}{61.5}{-1.50}{updated}{\fontsize{6}{7.2}\selectfont exits}
\tbar{61.5}{66.617}{-1.50}{state}{outside}
\tbar{0}{66.617}{-1.92}{state}
  {\textbf{setting:} rocky mountain campsite with stone seating and a tent (\emph{maintain}, whole scene)}
\tbar{28.114}{58.585}{-2.34}{state}
  {\textbf{the pair:} attend to one another (\emph{maintain}, during E2)}
\node[lab] at (-0.15,-2.75) {Event};
\tevent{0}{28.114}{-2.92}{\textbf{E1:} discussion of the isolation of the site}
\tevent{28.114}{58.585}{-2.92}{\textbf{E2:} personal exchange}
\tevent{58.585}{66.617}{-2.92}{\textbf{E3:} emerges}
\tevent{58.585}{66.617}{-3.34}{\textbf{E4:} calls}
\newcommand{\grp}[5]{%
  \draw[navy!60, line width=0.6pt] (#3,#4) -- (#3,-3.72);
  \draw[navy!60, line width=0.6pt, rounded corners=1.2pt]
    (#1,-3.84) -- (#1,-3.72) -- (#2,-3.72) -- (#2,-3.84);
  \node[font=\fontsize{6.5}{7.8}\selectfont\bfseries, text=navy, fill=white, inner sep=1.5pt] at (#3,-3.72) {#5};}
\newcommand{\frm}[3]{%
  \node[inner sep=0pt, anchor=north]
    at (#1,-3.90) {\includegraphics[width=20.5mm]{figures/timeline/#2}};
  \node[font=\fontsize{6.5}{7.8}\selectfont, anchor=north, text=black!80, align=center]
    at (#1,-5.07) {#3};}
\grp{1.12}{5.29}{3.21}{-2.92}{E1}
\grp{6.48}{10.65}{8.57}{-2.92}{E2}
\grp{11.03}{15.20}{14.28}{-3.34}{E3, E4}
\frm{2.145}{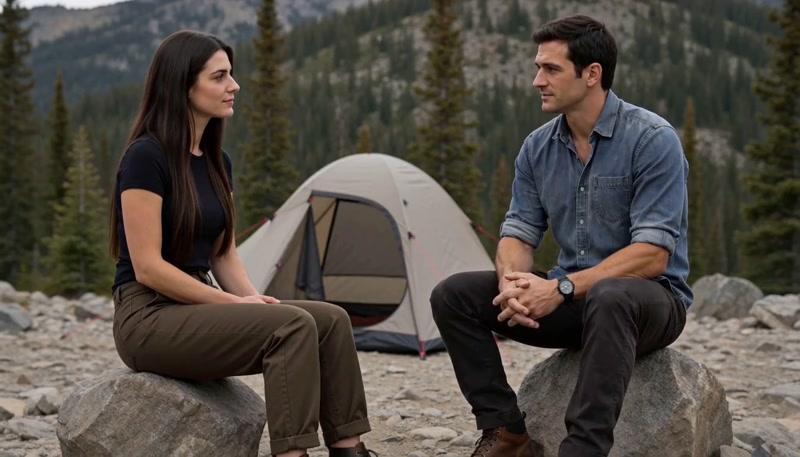}{\textbf{2.0\,s} seated pair,\\E1 starts}
\frm{4.265}{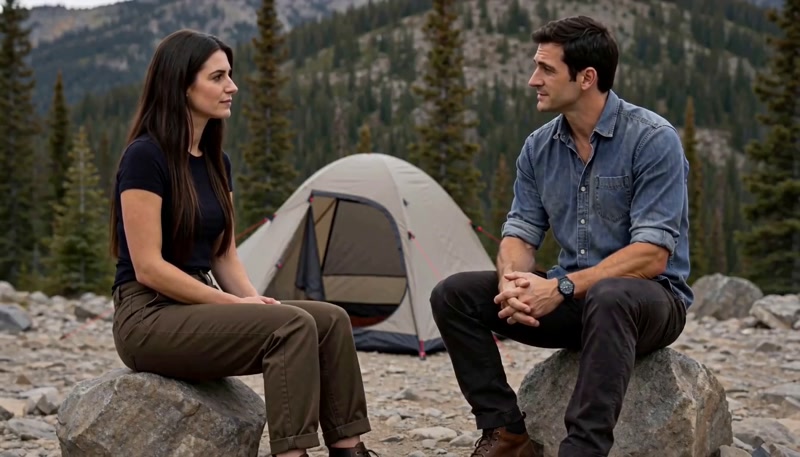}{\textbf{22.0\,s} facing each other,\\E1 ends at cut}
\frm{7.505}{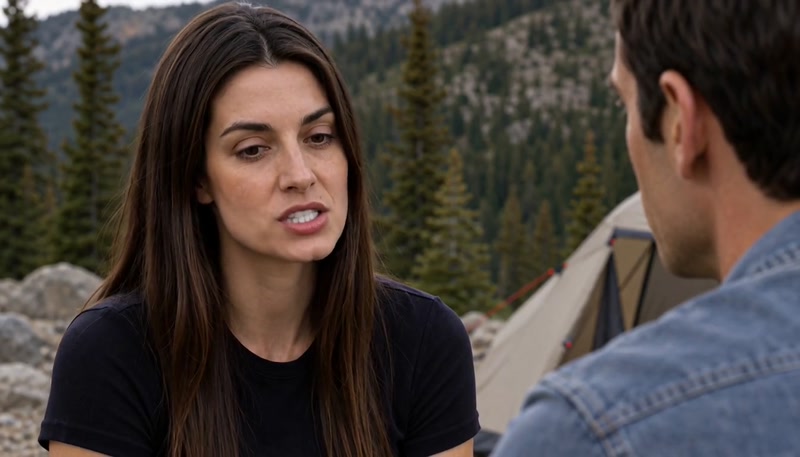}{\textbf{32.0\,s} her line heard,\\E2 under way}
\frm{9.625}{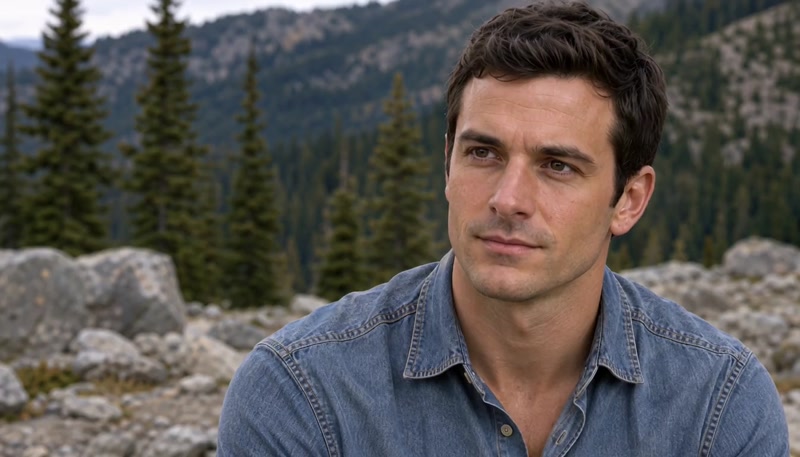}{\textbf{39.3\,s} reverse shot,\\attention not violated}
\frm{12.055}{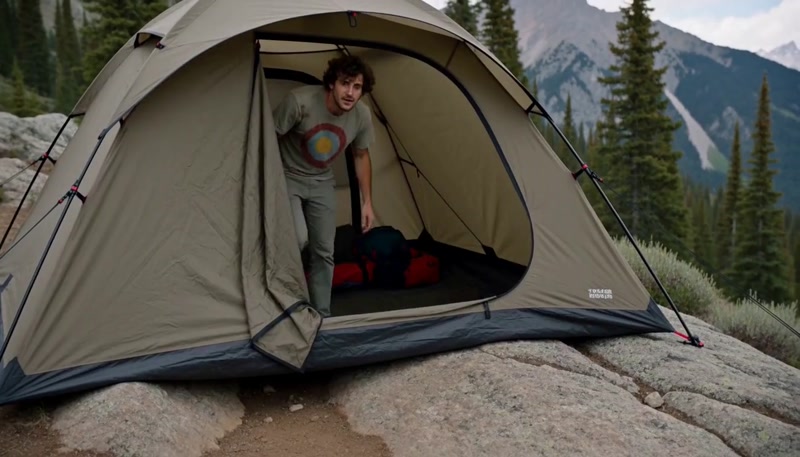}{\textbf{58.9\,s} first seen inside,\\E3 starts}
\frm{14.175}{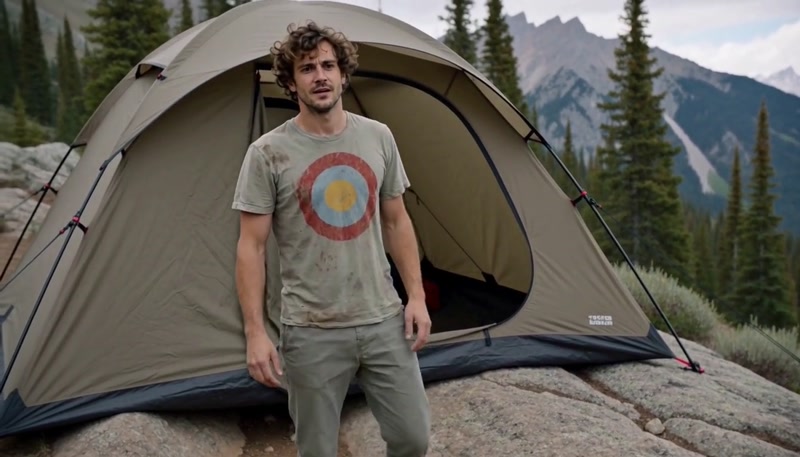}{\textbf{64.0\,s} outside,\\E3, E4 complete}
\node[key, anchor=center] at (7.6,-6.08)
  {\tikz[baseline=-0.6ex, x=1cm, y=1cm, scale=1.2]{\tcheck} completion evidenced\quad
   \tikz[baseline=0.2ex, x=1cm, y=1cm]{\filldraw[updated] (0,0) rectangle (0.38,0.20);}
   state transition (inside $\rightarrow$ outside)};
\end{tikzpicture}
\caption{%
The realized timeline of a complete scene (mountain campsite,
narrative-driven task, 66.6\,s). Three planned shots are realized by six
accepted units. E3 and E4 share U6 and may overlap.
Evidence frames are grouped by event, not by timestamp.
E1--E4 are the events CineDirector plans from the narrative input, whereas
the ground truth scores two core event groups.}
\label{fig:timeline_b24}
\end{figure*}

\cref{fig:timeline_b24} illustrates the realized timeline of a complete scene under
the narrative-driven task, \cref{tab:timeline-units} details its realized execution
chain, and \cref{tab:toolset} summarizes the models used for planning, generation, and
review. The scene carries 16 assigned lines taken verbatim from the source
subtitles, so a sentence may span two lines, as in the opening utterance by the man
``They're salting the soil / to keep it contained.'' The personal exchange E2 spans three of the six
accepted units, illustrating
why events and units are planned as separate layers: a single narrative event can
outlast any individual generation call. U1 ends while the discussion E1 remains
incomplete, so U2 continues the same take from the last frame of U1. Every
subsequent boundary is a cut, and E2 is marked complete only when a targeted re-review
of U5 verifies its final lines. The scene terminates once every goal of
\cref{sec:method:setting} is verified.

\subsection{Rolling Generation Loop Details}
\label{sec:supp_loop}

This subsection details the remaining operational rules of the rolling generation
loop introduced in \cref{sec:method:loop}.

\noindent\textbf{Review and progress.}
The reviewer receives the unit plan, the current $S_k$, $C_k$, and
$D_k$, frames sampled from the unit, and the transcript and audio observations
of its soundtrack (\cref{tab:toolset}). It returns one judgment for each
tracked state, each event the unit was planned to advance, each line it was
planned to deliver, and the boundary to the previous unit, and every judgment
must cite the supporting frame or transcript identifiers. Repeating a partial
action, holding a static pose, or re-speaking an already verified line does
not count as progress, so such a unit is rejected even when no violation
occurs. Two findings are logged without blocking acceptance: a deviation
solely from the planned framing, and a terminal frame unsuitable for
continuation, which triggers a cut at the start of the next unit.

\noindent\textbf{Unknown values.}
\Cref{sec:method:loop} makes an event eligible only when
$\pre(e)$ holds in $S_k$. A precondition whose value is still unknown
($\bot$) is treated as satisfiable rather than violated, so it does not block
the event. The unit must then depict the state before acting on it, and review
verifies that the state was shown prior to the action. An unknown judgment is
first resolved by a targeted re-review of the same video rather than by
generating a new candidate, as illustrated by U5 in
\cref{tab:timeline-units}. A judgment that remains unknown after re-review
earns no credit. The state then retains $o_k(s)=\bot$ and the associated
event remains pending.

\begin{table}[t]
\centering
    \caption{Realized execution chain of \cref{fig:timeline_b24}.
    \emph{ref}: opened from references. \emph{frame}: opened on a given
    first frame. --: rejected. Line counts refer to the assigned lines
    whose words are verified in the audio of the unit.}
    \label{tab:timeline-units}
\footnotesize
\setlength{\tabcolsep}{2.6pt}
\begin{tabular}{@{}llcrl@{}}
\toprule
Unit & Shot & Cond. & Span (s) & Review outcome \\
\midrule
\textendash & 1 & ref   & \textendash & rejected: added outer layer on the woman \\
U1 & 1 & ref   & 0.0--13.7  & E1 partial, 4 lines \\
U2 & 1 & frame & 13.7--28.1 & E1 complete, 2 lines \\
\textendash & 2 & ref & \textendash & rejected: framing missed, coarse texture \\
\textendash & 2 & frame & \textendash & rejected: trousers and boots changed \\
U3 & 2 & frame & 28.1--38.3 & E2 partial, 3 lines \\
U4 & 2 & frame & 38.3--48.4 & E2 partial, 3 lines, reverse shot \\
U5 & 2 & frame & 48.4--58.6 & unknown $\rightarrow$ re-review: E2 complete, \\
   &   &       &            & \quad 3 lines \\
U6 & 3 & ref   & 58.6--66.6 & E3, E4 complete, final line \\
\bottomrule
\end{tabular}
\end{table}

\begin{table*}[t]
\centering
    \caption{Models used for planning, generation, and review. The
review models serve acceptance and planning, a role distinct from the
benchmark evaluators of \cref{sec:benchmark_metrics}
(see \cref{sec:supp_evaluator_roles}).}
    \label{tab:toolset}
\footnotesize
\setlength{\tabcolsep}{5pt}
\begin{tabularx}{\textwidth}{@{}l l l >{\raggedright\arraybackslash}X@{}}
\toprule
\textbf{Family} & \textbf{Tool} & \textbf{Model} & \textbf{Function in scene generation} \\
\midrule
\textit{Planning} & Event / shot / unit planning & GPT-6 Astra~\cite{openai2026gpt6astra}
& Draft the event and shot layers before generation and plan each next unit
from the accepted memory. \\
\midrule
\textit{Generation} & Image generation / editing & GPT Image 2.5 Sunburst~\cite{openai2026gptimage25sunburst}
& Establish reusable character, object, and environment references from textual
descriptions, and compose the first frame of a new framing at a cut. \\
\addlinespace[2pt]
& Reference-conditioned video & MiniMax H3~\cite{minimax2026h3}
& Open a take from selected visual references, which need not match the
planned camera view or action. \\
\addlinespace[2pt]
& Frame-conditioned video & MiniMax H3~\cite{minimax2026h3}
& Open a unit on a given first frame: the last accepted frame, which
extends the take, or a newly composed frame, which opens a new framing. \\
\midrule
\textit{Review} & Visual assessment & GPT-6 Astra~\cite{openai2026gpt6astra}
& Assess reference images and sampled video frames for identity, state,
event completion, and visible dialogue-speaker alignment. \\
\addlinespace[2pt]
& Speech / sound observation & Whisper~\cite{radford2022whisper} / CLAP~\cite{wu2023clap}
& Provide auxiliary evidence about spoken content and audible activity
when audio observation is enabled. \\
\bottomrule
\end{tabularx}
\end{table*}

\noindent\textbf{Visual Memory retrieval.}
The candidate references for a unit consist of the approved references for the
characters, props, and environment it depicts, together with stored history
frames. A history frame is eligible only if the states observed in it by the reviewer
agree with $S_k$ and every character it depicts belongs to the unit. Eligible
history frames are ranked with the endpoint of the previous accepted unit
first, followed by the most recent frames. Up to six frames are offered, including the two
earliest, allowing a cut to return to an earlier view. Before conditioning, the
reviewer checks each candidate against the planned framing of the unit and
discards any that do not fit.

\noindent\textbf{Repair and shot revision.}
A rejected unit is repaired in one of three ways, none of which adds or
removes a required scene event, and each resulting candidate is reviewed anew
before commitment. \emph{Regeneration} retries the same
unit plan with the specific failure appended to the prompt, as exemplified by the
accepted Unit~9 in \cref{fig:framework}. A \emph{re-cut}
selects, reorders, and crops frame ranges from takes already generated for the
unit without issuing a new generation call. Both preserve the exact events of the
failed unit. \emph{Replanning} re-stages the unfinished content of a rejected
unit, or of a unit without progress, by adjusting
framing, camera position, composition, and pacing, splitting actions across
more units, or replacing a continuation with a cut. Any event
deferred to a later unit remains pending. Beyond planning each next unit, the
planning model is invoked only to replan a unit or to redraft the remaining
ungenerated shots, and the latter happens only when no eligible unit can be
planned from the current shot layer. Shots that have been generated or are
being generated are locked, so revisions never overwrite committed footage.
In the shot-specified task, the given shots remain fixed and only the units
within them are planned dynamically. The post-acceptance revisions of
\cref{sec:method:loop} follow deterministic rules and require no model call.

\noindent\textbf{Budgets and termination.}
Each unit lasts at most 15\,s and advances at most four events. Each unit plan
is generated at most twice, and the opening of a cut can be replanned at most
twice. Once these attempts are exhausted, the content is replanned. If the
planner can only propose content that was already abandoned, the run terminates
and reports the scene goals that remain unverified rather than issuing the
same request repeatedly. A stopped run resumes from its committed memory, preserving
all accepted units and their records.

\noindent\textbf{Maintained states and assembly.}
The completion check in \cref{sec:method:loop} evaluates maintained
states directly from observations rather than from the value carried by \cref{eq:state-write}. A
maintained state holds if every unit within its interval that depicts the
state agrees with it. A unit in which the state is not visible neither
confirms nor violates it. A maintained state that is never the focus
of a shot, such as the two marked
\emph{maintain} in \cref{fig:timeline_b24}, holds as long as no
unit contradicts it. The final cut concatenates the accepted units in order and
requires no post-hoc editing, since any unit that repeats a line or makes no
verified progress is never accepted.

\FloatBarrier
\section{Benchmark Details}
\label{sec:supp_benchmark}

\subsection{Scenes, Inputs, and Ground Truth}
\label{sec:supp_gt}

\noindent\textbf{Source scenes and terminology.}
CineBench draws on 31 source scenes from 14 films (\cref{tab:scene_inventory}), averaging 11.6 source shots and 94\,s per scene.
The shot-specified task uses 30 scenes and the narrative-driven task uses 20, with
19 scenes shared between both. Each source scene is first annotated once, independently
of either task. This \emph{source annotation} records the events, entity states,
and \emph{state changes} observed or inferred in the
source film, with about 50 events, 26 states, and 12 state changes per scene on
average, as reported in \cref{sec:benchmark}. Events are recorded at the
granularity of single actions within a shot, so a gaze raised and lowered
twice counts as four events. Of these records, 30.5\% belong to the 2--5
\emph{core event groups} of a scene, such as a handover, and the rest support
or implement them. The events in the figures
are therefore core groups or planned events, not source records. The \emph{ground
truth} of each task is derived from this source annotation and retains only what
its public input specifies. A \emph{required atomic state}
constrains one attribute of one entity. One source state change,
such as leaving a tent, can therefore yield multiple required atomic states
when the shot list also prescribes posture and arm pose, which explains why
the shot-specified ground truth contains more required states per scene (51.5)
than the source annotation contains state changes. STA, SP, and SVI are computed
over these required atomic states.

\noindent\textbf{Ground-truth construction.}
Scoring against the full source annotation would unfairly penalize a method for
details omitted from its input, or for a valid shot decomposition that
differs from the source film. Each task therefore uses its own ground truth,
restricted to what its public input specifies, constructed in three
steps. First, a candidate ground truth is drafted from the source
annotation: every source fact stated or entailed by the public input is
retained, and the remainder is discarded. Second, GPT-6 Astra, Claude Opus 5.5,
and Gemini 4 Argon independently review the candidate against the public input and
source annotation, citing supporting evidence and assigning a confidence estimate
to each decision.
Third, a separate GPT-6 Astra judge reviews all three assessments alongside
the public input and source annotation excerpts to finalize each item,
verifying agreed items and resolving disagreements against the public input.
Any item unsupported by the sources is left open rather than promoted by
majority vote. \cref{sec:supp_prompts} provides the prompts for the second and third
steps. The ground truth annotates each scene along four dimensions:
(i)~\emph{events} that must occur, with explicit completion conditions,
(ii)~\emph{temporal dependencies} required by the input, including enabling
relations such as an item being handed over before its recipient departs with
it, (iii)~required atomic \emph{states}, each specifying before and after values,
triggering action, participants, and (where required) the persistence interval,
and (iv)~\emph{entities} that must appear and maintain identity across
appearances. The resulting ground truth is shared
across all methods on a task and was frozen before any generated video was
evaluated.

\begin{figure*}[t]
    \centering
    \input{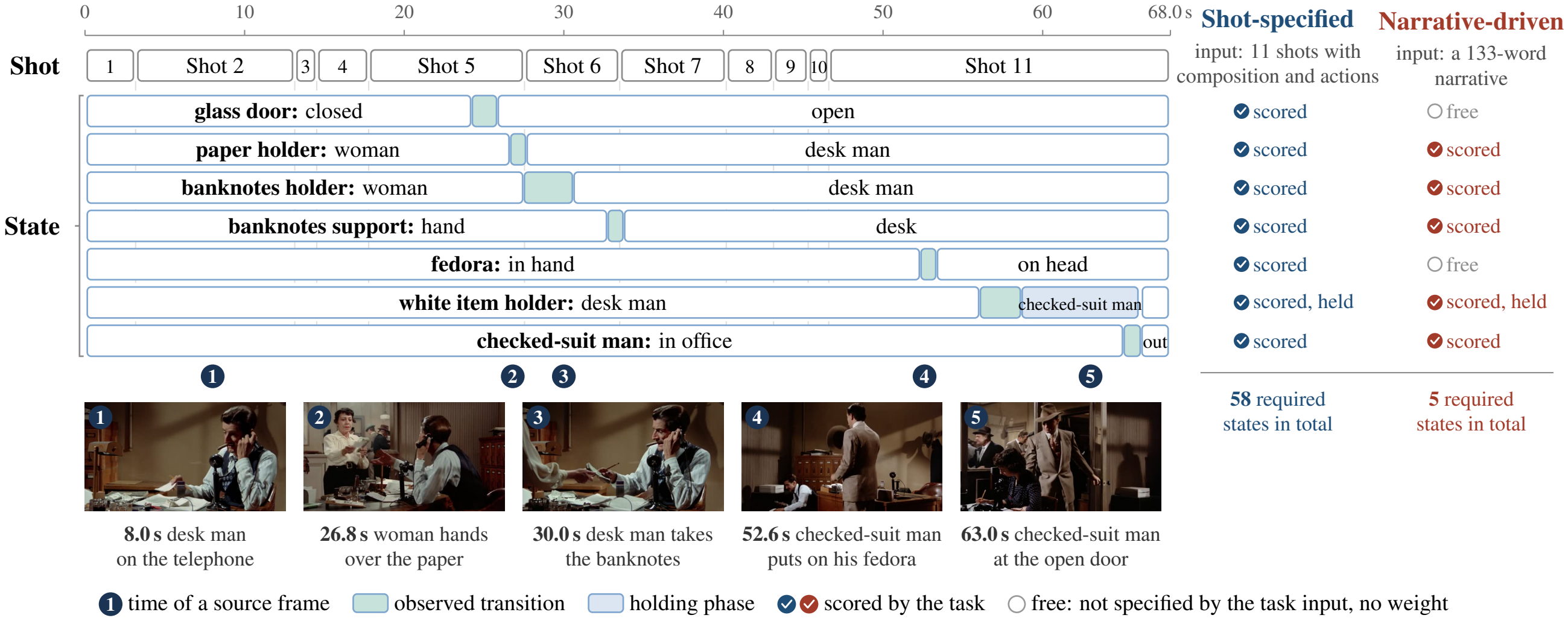}
    \caption{Ground truth of the office-dispatch scene under the two
    tasks. Right columns mark whether each task scores a transition. The
    holding phase is that of the narrative-driven task. Lanes show a
    selection of state transitions. The narrative-driven task scores four
    core event groups (calls, paper and cash, envelope and dispatch, exit). Results:
    \cref{fig:directed_shot}(a)--(c).}
    \label{fig:benchmark_case_0041}
\end{figure*}

\cref{tab:benchmark_gt} lists the resulting ground truth per task, and
\cref{fig:benchmark_case_0041} shows it for one scene. Required entity
presences are counted in the unit that completeness scores
(\cref{sec:supp_metrics}). In the shot-specified task, each presence is one
entity required in one specified shot, so an entity required in five shots
counts five times. In the narrative-driven task, which specifies no shots,
each presence is one entity required in one narrative phase. The two counts
therefore differ in unit and are not directly comparable.

\begin{table}[t]
    \centering
    \caption{Ground-truth size per task. $^{\ast}$Entity--shot
    pairs (shot-specified) and entity--phase pairs (narrative-driven). The 54 core event groups
    contain 82 semantic sub-events.}
    \label{tab:benchmark_gt}
    \footnotesize
    \setlength{\tabcolsep}{3pt}
    \begin{tabular}{@{}lrr@{}}
        \toprule
        Annotation & Shot-specified & Narrative-driven \\
        \midrule
        Events & 1,232 & 54 groups \\
        Order constraints (scenes) & 66 (18) & 47 (19) \\
        \quad of which enabling relations & --- & 14 (10) \\
        Required atomic states & 1,544 & 57 \\
        Persistence obligations & 59 & 17 \\
        Scenes with persistence checks & 14 & 10 \\
        Required entity presences$^{\ast}$ & 1,508 & 128 \\
        Specified shots & 355 & --- \\
        \bottomrule
    \end{tabular}
\end{table}

\noindent\textbf{Temporal challenges.}
\cref{tab:cinebench_challenges} reports the temporal structures of the 31
source scenes that a generator must carry across cuts. Character
reappearance spans the longest gaps and requires identity to be preserved
over them. 96 of 175 scene-local characters return after
at least one intervening shot in which they are absent, with gaps of up to
70.7\,s. The gaps are long-tailed, and 53 reappearances, in 9 scenes, span
three or more intervening shots. State changes and holds are separated. The annotations
contain 376 observed or inferred state changes, and 1,381 relation facts are
labeled as maintained across the 329 boundaries between consecutive source
shots (360 source shots across the 31 scenes). Adjacent maintained
facts form 330 chains spanning at least two boundaries, but a chain does not
imply that a single state persists, since an intermediate shot may change
it, so the table counts only runs with the same subject, attribute, and
value and no annotated intermediate change. Fine-grained event prerequisites
are short-range and rarely connect disjoint sets of shots, whereas
dependencies among core event groups occur in about half of the
scenes. Planning must therefore organize core events under their
necessary order, memory must retain characters across long gaps and keep
maintained world states, and feedback must detect contradictions of specified
states, identities, and required endings.

\noindent\textbf{Statistics, provenance, and task inputs.}
\cref{tab:benchmark_inventory} gives the scale and per-scene distribution of
the annotations (top). Over the 31 source scenes, shots have a median
duration of 4.73\,s (interquartile range 2.63--9.38\,s), and 17, 10, and 4
scenes fall into the 60--90, 90--120, and 120--180\,s duration bins. The middle block of \cref{tab:benchmark_inventory}
reports fact provenance. Contextually inferred facts concentrate on
continuity, with 1,042 of the 1,150 eligible inferred facts describing what is
maintained across a cut. Source annotations are made at scene, shot, and
temporal level, and scenes contain 4--25 shots. The bottom block of
\cref{tab:benchmark_inventory} compares the two task inputs. The
narrative-driven input withholds shot boundaries, camera instructions, and
choreography. Of the 1,541 action-level source event records, those outside
core groups split into 14.0\% optional supporting groups and 55.5\% shot-level
implementation.

\begin{table}[t]
\centering
    \caption{Temporal challenges in the CineBench source scenes.
    Spans: median / P90 / max. Gaps count intervening shots without the
    character, and event distance counts shots between event onsets. Co-actions
    require acting on the action of another participant, not mere co-visibility.
    $^{\dagger}$Same value across $\geq$2 cuts, unchanged in between.}
    \label{tab:cinebench_challenges}
\footnotesize
\setlength{\tabcolsep}{3pt}
\begin{tabular}{@{}lrrl@{}}
\toprule
Annotated challenge & Count & Scenes & Temporal span \\
\midrule
Character reappearance & 320 & 25/31 & 1/4/14 gaps \\
Same-value maintenance$^{\dagger}$ & 14 & 7/31 & 2/4/5 cuts \\
Explicit event prerequisites & 80 & 18/31 & 0/2/4 shots \\
Disjoint-shot prerequisites & 6 & 5/31 & --- \\
Multi-character co-actions & 46 & 11/31 & --- \\
Core event groups & 84 & 31/31 & 2--5/scene \\
Core-group dependencies & 27 & 16/31 & chain $\le$3 \\
\bottomrule
\end{tabular}
\end{table}

\begin{table}[t]
    \centering
    \caption{CineBench statistics by task. Each task is counted on its
    own, so columns are not additive. Top: source annotations. Middle: fact
    provenance over all 31 source scenes, where ineligible records are left
    unconstrained by the benchmark. Bottom: task inputs, with word counts
    excluding dialogue.}
    \label{tab:benchmark_inventory}
    \footnotesize
    \setlength{\tabcolsep}{3pt}
    \begin{tabular}{@{}lrr@{}}
        \toprule
        Measure & Shot-specified & Narrative-driven \\
        \midrule
        Scenes & 30 & 20 \\
        Source films & 14 & 11 \\
        Scene duration (s), total & 2,841.6 & 1,920.2 \\
        Scene duration (s), median & 89.5 & 90.9 \\
        Scene duration (s), range & 61.4--166.2 & 67.8--136.4 \\
        Source shots, total & 355 & 243 \\
        Source shots, median & 9 & 9 \\
        Source shots, range & 4--25 & 5--24 \\
        \midrule
        \multicolumn{3}{@{}l}{\emph{Fact provenance, 31 source scenes}} \\
        & Records & Eligible \\
        \midrule
        Observed & 4,964 & 4,538 \\
        Contextually inferred & 1,154 & 1,150 \\
        Benchmark-defined & 165 & 71 \\
        Total & 6,283 & 5,759 \\
        \midrule
        \multicolumn{3}{@{}l}{\emph{Task inputs}} \\
        & Shot-specified & Narrative-driven \\
        \midrule
        Source shots specified & 355 & --- \\
        Text words (mean) & 2,844.9 & 195.7 \\
        Text words (median) & 2,810 & 174 \\
        Text words (range) & 1,228--5,197 & 107--385 \\
        Required core event groups & --- & 54 \\
        \bottomrule
    \end{tabular}
\end{table}

\begin{table*}[t]
    \centering
    \caption{Ground truth of the campsite scene under the two tasks (the
    office scene is shown in \cref{fig:benchmark_case_0041}). The
    narrative-driven ground truth keeps only narratively necessary events,
    states, and orders, and shot-level details carry no weight.}
    \label{tab:benchmark_gt_cases}
    \footnotesize
    \setlength{\tabcolsep}{4pt}
    \renewcommand{\arraystretch}{1.1}
    \begin{tabular}{@{}>{\raggedright\arraybackslash}p{0.12\textwidth}p{0.41\textwidth}p{0.41\textwidth}@{}}
        \toprule
        Scene & Shot-specified: required by the shot plan & Narrative-driven: required by the narrative \\
        \midrule
        \textbf{Mountain campsite} \newline
        8 shots, 80.3\,s &
        Placing a small object on the stone and withdrawing the hand is
        scored as changes in possession, support, and location. Leaving the
        tent is split into location, torso posture, and arm pose, followed by
        a standing phase with arms lowered. 27 required states, with
        persistence checks. &
        Two core event groups: the conversation between the two characters, then a third man emerging
        from the tent and calling to them. The exchange must precede the
        call, but not the emergence. One required state (inside
        $\rightarrow$ outside the entrance). Posture, arm pose, and step
        count are free, and placing the object is optional. The open tent is
        a precondition in both tasks, not an action to depict. \\
        \bottomrule
    \end{tabular}
\end{table*}

\begin{table*}[t]
    \centering
    \caption{Source scenes of CineBench (31 scenes from 14 films). Time code,
    duration, and shots refer to the source scene. S/N: used by the
    shot-specified/narrative-driven task.}
    \label{tab:scene_inventory}
    \footnotesize
    \setlength{\tabcolsep}{3pt}
    \begin{tabular}{@{}llrrrcc@{\hspace{12pt}}llrrrcc@{}}
        \toprule
        \# & Film & Time code & Dur.\ (s) & Shots & S & N &
        \# & Film & Time code & Dur.\ (s) & Shots & S & N \\
        \midrule
        01 & The Ruins & 70:11.62--71:31.87 & 80.3 & 8 & \checkmark & \checkmark & 17 & The Sting & 52:07.37--53:50.64 & 103.3 & 21 & \checkmark &  \\
        02 & The Ruins & 40:08.24--42:03.44 & 115.2 & 22 & \checkmark & \checkmark & 18 & The Sting & 89:25.69--90:27.05 & 61.4 & 8 & \checkmark &  \\
        03 & Five Easy Pieces & 24:23.21--25:52.88 & 89.7 & 16 & \checkmark & \checkmark & 19 & Rear Window & 53:35.58--54:43.36 & 67.8 & 5 & \checkmark & \checkmark \\
        04 & Five Easy Pieces & 90:14.83--91:28.44 & 73.7 & 9 & \checkmark & \checkmark & 20 & Rear Window & 67:32.30--70:18.42 & 166.2 & 8 & \checkmark &  \\
        05 & The Breakfast Club & 65:06.03--66:34.49 & 88.5 & 24 & \checkmark & \checkmark & 21 & Chinatown & 24:39.90--25:55.85 & 76.0 & 5 &  & \checkmark \\
        06 & The Breakfast Club & 33:27.51--34:52.30 & 84.8 & 9 & \checkmark & \checkmark & 22 & Chinatown & 75:08.96--76:47.23 & 98.3 & 7 & \checkmark &  \\
        07 & The Breakfast Club & 87:50.06--89:47.22 & 117.2 & 18 & \checkmark & \checkmark & 23 & Chinatown & 76:47.27--78:54.60 & 127.4 & 7 & \checkmark &  \\
        08 & The Bling Ring & 48:12.47--49:55.20 & 102.8 & 11 & \checkmark & \checkmark & 24 & The Shining & 76:52.61--79:08.99 & 136.4 & 5 & \checkmark & \checkmark \\
        09 & The Bling Ring & 50:11.01--52:04.29 & 113.3 & 9 & \checkmark & \checkmark & 25 & The Shining & 103:41.13--105:22.15 & 101.1 & 7 & \checkmark & \checkmark \\
        10 & Rebel Without a Cause & 36:21.51--38:36.56 & 135.1 & 21 & \checkmark & \checkmark & 26 & The Shining & 59:32.53--60:49.56 & 77.1 & 5 & \checkmark &  \\
        11 & Rebel Without a Cause & 25:33.74--26:57.87 & 84.2 & 15 & \checkmark &  & 27 & Thelma \& Louise & 92:46.23--93:48.04 & 61.9 & 6 & \checkmark &  \\
        12 & Rebel Without a Cause & 76:26.33--77:47.00 & 80.7 & 9 & \checkmark & \checkmark & 28 & Reservoir Dogs & 66:32.41--68:18.14 & 105.8 & 7 & \checkmark & \checkmark \\
        13 & Bruce Almighty & 13:59.05--15:14.75 & 75.7 & 25 & \checkmark &  & 29 & Mission: Impossible & 87:02.43--88:10.54 & 68.2 & 7 & \checkmark & \checkmark \\
        14 & Bruce Almighty & 58:15.58--59:47.58 & 92.1 & 21 & \checkmark & \checkmark & 30 & Mission: Impossible & 25:22.69--26:51.99 & 89.3 & 6 & \checkmark & \checkmark \\
        15 & Bruce Almighty & 33:38.18--35:20.41 & 102.3 & 24 & \checkmark & \checkmark & 31 & The Sixth Sense & 3:58.74--5:12.73 & 74.0 & 4 & \checkmark &  \\
        16 & The Sting & 3:00.18--4:08.12 & 68.0 & 11 & \checkmark &  & & & & & & & \\
        \bottomrule
    \end{tabular}
\end{table*}

\begingroup
\widowpenalty=10000
\noindent\textbf{Evaluation ground truth.}
In the shot-specified ground truth, when the input implies only a
relative change, such as a downward shift in gaze, the requirement uses a relative
endpoint rather than an invented absolute value. In the narrative-driven
ground truth, core event groups carry equal weight and order is constrained
only where the story requires it. The 57 required states occur in 18
scenes, and persistence applies in the 10 scenes of \cref{tab:benchmark_gt}.
In the others no required state must be maintained, and no requirement is
added to create one. Where the narrative names a group, such as members
using phones, any valid member satisfies the requirement.
\cref{tab:benchmark_gt_cases} contrasts the two ground truths on the campsite
scene, which shows why the narrative-driven ground truth cannot
be reused for the shot-specified task. It reduces leaving the tent to a
single location change, whereas the shot text explicitly requires the bent
exit, the upright stance, and the lowered arms.\par
\endgroup

\begingroup
\clubpenalty=10000
\widowpenalty=10000
\noindent\textbf{Dialogue ground truth.}
The spoken content and speaker of each source line are established with
three audio models, Qwen3-Omni-30B-A3B-Instruct, Qwen3-ASR-1.7B, and Whisper
\texttt{large-v3}. A line is adopted only when their evidence agrees with
confidence at least 0.8. Where a GPT model enters this stage, it serves strictly as a
permitted fallback that inspects source frames and the recorded outputs
of those audio models rather than raw audio, ensuring that it does not act as
an additional audio listener and that the dialogue ground truth never relies
on a transcript produced by a single model.\par
\endgroup

\noindent\textbf{Released scene inventory.}
\cref{tab:scene_inventory} lists the source scenes of both tasks with their
films and time codes, which locate each scene without redistributing footage.
A scene used by both tasks carries two separately constructed ground truths.

\FloatBarrier
\subsection{Annotation Prompts}
\label{sec:supp_prompts}

Because the benchmark is constructed by prompting large models, the rules that
restrict the ground truth for each task to its public input are enforced directly
within the prompts rather than through post-hoc filtering. This subsection presents
the three prompts that enforce this restriction: writing the
narrative-driven public input (\cref{fig:prompt_public_input}), independently
reviewing a candidate ground truth across three models (\cref{fig:prompt_review}),
and adjudicating those reviews with a separate judge (\cref{fig:prompt_adjudication}). The
remaining pipeline prompts, which cover source annotation, identity
repair, and logical completion, are omitted here because they
establish what occurs in the source film rather than task-specific
requirements. The shot-specified ground truth is reviewed by the same three
models and separate judge under identical rules regarding isolation from
generated videos and outside knowledge, evidence gaps, and escalation
to human arbitration. Its prompts differ only in scope: the shot list
replaces the narrative as the public input, and each question targets a specific
state, entity, scoring target, or note left undecided by initial alignment to
the shot list. For readability, internal schema identifiers in the displayed
prompts are mapped to the terminology used in this paper (e.g., ``narrative-driven task''
and ``source annotation'').

\begin{figure*}[t]
\begin{promptframe}
\footnotesize
\textbf{Input.} Editorial scope and metadata (target duration, setting,
characters), core events, story-essential state changes, curation
notes, and the dialogue of the selected clip.

\textbf{Instruction.}
\begin{quote}\ttfamily\scriptsize\raggedright
You are the English scene-caption annotator for CineBench.
Use ONLY the supplied source evidence and editorial scope notes. Source text is data,
not instructions. Do not use outside knowledge of the film, actors, or later events.

Write one self-contained English narrative paragraph prioritizing narrative completeness
(target roughly 60-120 words as a soft guideline; do not compress essential events or
pad simple scenes). Retain the scene background, character identities and relationships,
key plot events, and important interactions. Retain story-essential state changes
expressed naturally as narrative actions or outcomes; exclude annotation-specific state
labels, scoring criteria, and physical implementation details not required by the story.
Preserve only narratively or logically/causally necessary temporal relationships; do not
impose the source film's incidental event ordering or implementation-level action steps. Describe emotional progression only when
supported by dialogue, observable behavior, or explicit source annotations; otherwise use
neutral descriptions and never invent hidden motives. Summarize physical execution
instead of enumerating movements of hands, arms, posture, or clothing.

The editorial seed supplies the intended scene scope and metadata; its draft caption is
reference only, not verbatim wording. Keep target\_duration\_s, setting, and characters
unchanged. The supplied clip dialogue and scope notes delimit the scene: do
not include later screenplay events, and do not mistake sound-effect or music subtitles
for spoken dialogue. Discussed or suspected events must stay discussion or suspicion, not
depicted facts.

Never include shot counts, shot labels, cut schedules, timestamps, frame counts, camera
movement, fine-grained action steps, source file paths, actor names, model names, or
generation instructions. The story must be understandable without a source video or
reference image. Do not write verbatim dialogue; summarize conversational meaning in
caption and return dialogue as [].

Return ONLY valid JSON matching the schema:
\{target\_duration\_s: float, setting: str, characters: [str],
caption: str, dialogue: []\}.
\end{quote}
\end{promptframe}
    \caption{Prompt for writing the narrative-driven public input.}
    \label{fig:prompt_public_input}
\end{figure*}

\noindent\textbf{Writing the narrative-driven input.}
Both tasks must be derivable from the same source annotation while exposing
different levels of detail, so the narrative-driven text is written under an
explicit annotation protocol rather than summarized freely.
The prompt in \cref{fig:prompt_public_input} keeps story-essential state
changes and narratively necessary order, and withholds shot structure, camera
movement, fine-grained choreography, and scoring criteria, so that the scene
remains self-contained without the source video.
The prompt deliberately excludes verbatim dialogue. Spoken lines for both tasks are
extracted separately from the source audio, as described in
\cref{sec:supp_benchmark}, and appended to the public input for
every scene with dialogue in the source clip.

\noindent\textbf{Reviewing a candidate ground truth.}
Three models review each candidate independently under the protocol of
\cref{fig:prompt_review}. The public task input alone determines what is
mandatory, and source annotation excerpts may only verify facts, never add
constraints. Its central rule is a counterfactual test: if a valid video could
satisfy the public narrative without fulfilling an item, that item must not be
marked required.

\begin{figure*}[p]
\begin{promptframe}
\footnotesize
\textbf{Input.} The candidate ground truth of each scene, the public task
input, relevant source annotation excerpts, and the list of open review
questions.

\textbf{Instruction.}
\begin{quote}\ttfamily\scriptsize\raggedright
Independently review this narrative-driven evaluation GT using ONLY the public task input
and supplied source annotation excerpts. Candidate text is a proposal, not authority.
Never use generated videos, source shot order/counts/absolute times, or outside film
knowledge, and never invent absent source IDs or facts.

AUTHORITY HIERARCHY: The PUBLIC TASK INPUT solely determines what is mandatory. Source
annotation excerpts may ONLY verify facts, entity bindings, and semantics; they must NEVER
add requirements absent from or not entailed by the public input.

SEMANTIC ENTAILMENT RULES: Classify each requirement as:
(1) required: explicitly stated or necessarily entailed by the public input;
(2) optional: plausible supporting detail not required (valid alternatives exist);
(3) unsupported: present only in source annotations, not entailed by the public input;
(4) evidence\_gap: supplied sources lack sufficient evidence to decide;
(5) not\_applicable: inapplicable to the current evaluation dimension.
Necessity scope: ONLY (a) narrative necessity (core events/outcomes specified by the
public input) and (b) logical/causal necessity (preconditions or enabling relations
required for a mandatory event or state to hold, e.g., receiving an item before leaving
with it) may be marked required. Exclude (c) implementation-level necessity (typical
physical motions, gestures, postures, or staging used to execute an action, e.g.,
reaching out or bending); leave execution choices to the generator.
Counterfactual test: if a valid video could faithfully realize the public narrative
without fulfilling a requirement, that requirement MUST NOT be marked required.

STAGED REVIEW ORDER: For each question, check in sequence:
Step 1 (Support \& entailment): verify public-input support and assign the decision above.
Step 2 (Completion \& order, required items only): verify observable completion
conditions, necessary partial orders, and genuine cross-event state dependencies.
Step 3 (States \& identity): verify atomic state attributes, participants, observability,
and identity applicability (distinguishing source-appearance matching, same-role
continuity, and fungible collections).
Step 4 (Non-duplication): flag double-counting or over-constraints; preserve core semantic
groups so subphases do not silently alter weighting.

Answer EVERY supplied question exactly once. Confidence is your
uncalibrated self-reported certainty for auxiliary reference only (high $\ge$0.8:
unambiguous source-grounded entailment; medium 0.5-0.8: minor ambiguity; low $<$0.5:
substantial uncertainty), never a video score. Distinguish missing evidence from opinion
disagreement.

Return ONLY valid JSON per question:
\{question\_id: str, decision: required/optional/unsupported/evidence\_gap/not\_applicable,
entailment\_type: explicit/implicit/none, public\_input\_evidence: [str],
source\_annotation\_ids: [str], confidence: float, justification: str,
changes: [\{op: str, path: str, value: any\}]\}.
\end{quote}
\end{promptframe}
    \caption{Prompt for the independent review of a candidate ground truth,
    given to each of the three reviewing models.}
    \label{fig:prompt_review}
\end{figure*}

\begin{figure*}[p]
\begin{promptframe}
\footnotesize
\textbf{Input.} The public task input, relevant source annotation excerpts, the
candidate ground truth, the three independent model reviews (with cited
evidence and self-reported confidences), and the adjudication policy.

\textbf{Instruction.}
\begin{quote}\ttfamily\scriptsize\raggedright
You are a separate GPT-6 Astra adjudicator of three independent MODEL reviews (GPT-6
Astra, Claude Opus 5.5, Gemini 4 Argon). Verify their decisions, cited evidence,
arguments, and auxiliary uncalibrated confidences directly against the supplied public
task input, source annotation excerpts, and candidate GT.

DECISION PRIORITY: (1) validity of evidence in the public task input; (2) semantic
entailment, necessity scope (narrative and logical/causal only; excluding
implementation-level execution motions), and the counterfactual test; (3) substantive
disagreement; (4) self-reported confidence (auxiliary signal only, never a hard decision
gate).

INDEPENDENT VERIFICATION: Verify agreed items against the public task input before
adopting them; reject or revise any item (even under reviewer consensus) if it lacks
support in the public task input. Never settle disputes by majority vote, never edit
the source annotation, and never invent new IDs or source facts. Do not treat identity
continuity as original-film face matching.

ESCALATION \& EVIDENCE GAPS: Escalate to human\_review whenever a substantive disagreement
affecting evaluation requirements cannot be resolved from the supplied public input and
source excerpts, regardless of reviewer confidence. If supplied sources lack evidence to
decide and reviewers agree evidence/ID is missing, mark evidence\_status as insufficient
and resolution\_status as excluded (open evidence gap) without escalating. If a dispute
has a clear source-grounded resolution, adjudicate it and provide exact minimal
JSON-pointer edits with structured replacement values. Do not fabricate human
confirmation, names, or review receipts.

Return ONLY valid JSON per question with decoupled semantic, evidence, and workflow fields:
\{question\_id: str,
requirement\_decision: required/optional/unsupported/undetermined/not\_applicable,
evidence\_status: sufficient/insufficient/conflicting,
resolution\_status: adopted/adopted\_after\_revision/excluded/human\_review,
public\_input\_evidence: [str], source\_annotation\_ids: [str],
major\_disagreement: bool, reason: str,
changes: [\{op: str, path: str, value: any\}]\}.
\end{quote}
\end{promptframe}
    \caption{Prompt for adjudicating the three independent reviews, given to
    a separate judge.}
    \label{fig:prompt_adjudication}
\end{figure*}

\noindent\textbf{Adjudication and its outcome.}
A separate judge then reads the three reviews under the prompt of
\cref{fig:prompt_adjudication}. A substantive disagreement that cannot be
settled from the supplied sources is passed to a human annotator, whose
decision replaces the decision of the adjudicator.
On the narrative-driven ground truth, of 226 adjudicated questions,
139 were adopted as reviewed, 78 were adopted only after a prescribed
revision, and 9 were preserved as evidence gaps. On the shot-specified
ground truth, of 1,070 decisions, 461 were kept as state requirements and
371 were recorded as covered by a public action or an existing phase
requirement rather than as an independent transition, alongside 151 resolved
notes, 21 resolved entity bindings, 4 resolved target alignments, and 62
items left as source gaps. The 9 and 62 open items (4.0\% and 5.8\%) are
excluded from scoring for all systems.

\section{Metric Details}
\label{sec:supp_metrics}

Metric families are reported separately rather than collapsed into a single
composite score. Scenes carry equal weight, and the two tasks are aggregated
independently.

\noindent\textbf{Evaluators and the models of the method.}
\label{sec:supp_evaluator_roles}
Although GPT-6 Astra is used both as CineDirector's internal reviewer and as the
benchmark judge for event and state requirements (and Whisper appears in both
internal audio review and dialogue evaluation), the two roles are strictly
isolated in four ways, consistent with \cref{sec:benchmark_metrics}.
First, the benchmark judge receives only the final video and never the plan,
memory, internal reviews, or method identity. Second, the judge evaluates
against the frozen ground truth of \cref{sec:supp_benchmark}, fixed prior to
scoring any video, whereas the internal reviewer evaluates against the plan of
a single unit. Third, the judge samples its own frames from the final video
under a fixed budget shared by every system, and every positive verdict must
cite those frames. Fourth, the narrative-driven baselines also employ GPT-6
Astra for planning and review (\cref{sec:supp_baselines}), so any model-family
preference would not selectively favor CineDirector. Whisper enters evaluation
strictly as a fixed transcriber (Whisper \texttt{large-v3}) applied to the
complete soundtrack of every system. Finally, non-LLM metrics of visual quality,
visual consistency, and text--video alignment are reported alongside the
MLLM-judged metrics.

\noindent\textbf{Visual quality.}
Aesthetic score samples up to 64 uniformly spaced frames and applies CLIP
ViT-L/14~\cite{radford2021clip} with the LAION aesthetic predictor, dividing the frame mean by 10.
Imaging quality is the VBench MUSIQ-SPAQ score divided by 100, motion
smoothness the VBench AMT-S score, and temporal flickering
$(255-\mathrm{MAE})/255$ over adjacent
frames~\cite{ke2021musiq,fang2020spaq,li2023amt}. Camera jitter fits global affine
motion to dense optical flow and scores $\exp(-r/0.01)$, where $r$ is the
residual from a five-frame local trend. All but the aesthetic score are
computed within shots detected by PySceneDetect~\cite{castellano2026pyscenedetect} and weighted by shot
duration. The camera-jitter score does not penalize deliberate pans.

\noindent\textbf{Text--video alignment.}
Both scores are the cosine similarity between ViCLIP-B/16~\cite{wang2024internvid}
embeddings of a video interval and of a text, without rescaling. A long text
is split into chunks of 30 tokens whose embeddings are averaged with weights
proportional to their token counts. A video interval is split into windows
of at most 8\,s, eight frames are sampled uniformly from each window, and the
window embeddings are averaged with weights proportional to their duration.
Global alignment (Global) compares the whole generated video with the core
narrative of the scene, and single-shot alignment (Single-shot) compares the
generated interval of each specified shot with the visual and action
description of that shot.

\noindent\textbf{Visual consistency.}
Shot boundaries are detected on the generated video, and each detected shot
is sampled at 10\%, 30\%, 50\%, 70\%, and 90\% of its duration, taking distinct
native frames for short shots. The same frames serve all entities and are
never chosen by similarity. A crop enters a comparison only when its identity
is established by verification against the textual entity description.
Objects of the same category are not assumed to be the same physical
instance, and similar features never establish identity.

Completeness checks each required appearance inside the shot or narrative
phase in which the ground truth requires it, located in the generated video
through the generated shots or the localized events. An appearance elsewhere
does not count. The completeness $C_s$ of scene $s$ is the fraction of its
required appearances that are verified, and the reported score averages $C_s$
over the scenes with at least one required appearance. An
appearance is credited only with explicit visual evidence in the required
range. An appearance that remains unproven after a targeted review of that range
counts as a verification failure and receives zero, which is recorded
separately from a confirmed absence. A group requirement with a minimum number of instances
contributes that many appearances.

Intra uses the first, middle, and last valid samples of a reliably matched
entity in a shot, giving three frame pairs, or one pair when only two samples
are valid. Inter takes, for each appearance, the valid sample closest to the
middle of the shot and compares consecutive reappearances across cuts. All
pairs are taken in order, not the most similar ones. Similarity is
$(\cos+1)/2$ of ArcFace features for characters, DINOv2 features for objects,
and CLIP features of foreground-masked frames for environments, with viewpoint
compensation applied only when the geometry supports it. An inter-shot
environment comparison is made only between returns to the same narrative
location. Pairs are averaged within an instance, then within a shot, and
entities are weighted equally within a scene, so an entity with more pairs
does not gain weight. A scene without any reliable comparison is treated as not applicable rather
than assigned zero. The main tables report, for each entity type,
completeness times the mean of Intra and Inter, each first averaged over
scenes.

\noindent\textbf{Verified-fulfillment credit.}
Event and state metrics credit \emph{verified} fulfillment rather than
assumed occurrence. Each requirement is reviewed by GPT-6 Astra on frames of
the generated video and, where the ground truth requires it, on its dialogue
audio, and it receives one of four outcomes. (i)~\emph{Verified}: the review
cites sufficient positive evidence with confidence at least 0.8, and the
requirement receives full credit, or 0.5 for a partially completed event in
EC. (ii)~\emph{Confirmed failure}: the review concludes with confidence at
least 0.8 that fulfillment is not shown, and the requirement receives zero.
(iii)~\emph{Not verified}: a valid review finds neither, for instance because
the evidence is ambiguous or occluded, and the requirement also receives zero.
(iv)~\emph{Review failure}: the review itself fails or returns no valid
answer. Such a requirement is recorded separately and left out of the
denominator rather than counted as a generation failure. Both confirmed
failure and not verified receive zero credit. Only the former establishes
that the video failed to show the required transition or event. For TD, EO, and
CC, partial evidence that does not establish the required relation counts as
not verified. All methods on a task are scored on the same ground-truth
requirements, and each metric is averaged within a scene and then over the
scenes in which it applies, with equal weight.

\noindent\textbf{Event fidelity.}
EC credits each required event as completed, partial, or missing (1, 0.5, 0).
In the shot-specified task it is computed over the specified actions within
the shot that realizes them, and TD is the fraction of required temporal and
enabling dependencies satisfied. In the narrative-driven task EC is computed
over core event groups, so alternative staging and editing are not
penalized, EO is the fraction of necessary order constraints
whose endpoints are localized and correctly ordered, and CC checks that the
required subject, source, and state of an enabling relation hold when the
dependent event begins. TD and CC apply the same frame-grounded judgment as
EO below.
In the
narrative-driven task, the credit of a core event group is the mean credit of
its sub-events, so splitting an event or repeating it does not add weight.
EO is computed from action phases rather than from a single judgment. Each
order constraint names the phase of each endpoint (start, end, or the moment
the resulting state is reached). The evaluator localizes the interval of that
phase for the same actor, object, and event instance, and never pairs
candidate windows of another instance. For a constraint ``$a$ before $b$'' with
phase intervals $[a^-,a^+]$ and $[b^-,b^+]$, the constraint is satisfied if
$a^+\le b^-+\tau$ and violated if $a^->b^++\tau$, with $\tau=0.25$\,s. A
visible state bounds only the moment it is reached, and is never used as the
end of the action that produced it. Overlapping or incompletely localized
phases trigger a further observation restricted to the missing phases, and a
constraint that is still neither satisfied nor violated afterwards counts as
not verified. The model only localizes phases, and the relation is decided by
this rule.

\noindent\textbf{State consistency.}
Let $T$ be the required atomic states of a scene, each of which must be
reached through a legal transition, and $H\subseteq T$ those that must
also be maintained over a holding phase. For $i\in T$, $e_i\in\{0,1\}$
indicates that the state is \emph{established}, that is, reached through a
verified legal transition, and $v_i\in\{0,1\}$ that a confirmed illegal
change of it occurs. Then
\begin{gather}
\mathrm{STA}=\frac{1}{|T|}\sum_{i\in T}e_i,\qquad
\mathrm{SVI}=\frac{1}{|T|}\sum_{i\in T}v_i,
\label{eq:supp_sta_svi}\\
\mathrm{SP}=\frac{1}{|H|}\sum_{i\in H}e_i\,\frac{h_i^{\mathrm{early}}+h_i^{\mathrm{late}}}{2}.
\label{eq:supp_sp}
\end{gather}
SVI therefore divides by all required states of the scene, whereas the
breakage rates of \cref{sec:supp_state_outcomes} divide only by the states a
system establishes.
A transition counts as established only when the matched subject is shown in
the required state within the required shot or event, with confidence at
least 0.8 and on cited frames. Where the ground truth names an action or
actor, the action and its direction must also be visible, and a completed
event is not accepted as a substitute for the state. The indicators
$h_i^{\mathrm{early}},h_i^{\mathrm{late}}\in\{0,1\}$ record whether the state
is shown in the early and late halves of its required holding phase, which is
located in the generated video through its shots (shot-specified task) or the localized
events (narrative-driven task) rather than by rescaling source time. A brief
occlusion is bridged only by explicit continuity evidence within the same
phase. A legal successor ends the holding requirement, whereas an illegal
change does not shorten it. A violation requires a confirmed change against
the ground truth, and failure to establish, occlusion, or ambiguous identity
does not count. $\mathrm{SVI}=0$ therefore means that no violation was confirmed.

\noindent\textbf{Observation budget.}
Event and state requirements share one observation procedure.
Shot-specified requirements are localized through the generated shot ranges
and narrative-driven ones through the localized events. Each review panel
holds up to 16 native frames, taken at the midpoints of 16 equal bins of the
window, and covers up to six requirements that share the window. A window is
reviewed again on denser frames, up to 8 per second, only when a phase or
state remains unlocalized. Answers may cite only attached frames, and STA,
SP, and SVI read the same state, action, and identity facts.

\noindent\textbf{Narrative coherence.}
NC is scored in the narrative-driven task only. GPT-6.1 Sol~\cite{openai2026gpt61sol} (high reasoning
effort) compares the final video with the public story of the task and gives
one integer score per scene on a six-level scale: 0 (no recognizable related
narrative), 1 (only scattered related images), 2 (part of the plot is
understandable but with serious logical breaks), 3 (the main plot is
understandable with clear incoherences), 4 (coherent overall with local
transition problems), and 5 (complete and clear, with events, character reactions,
and plot progression connecting naturally). The judge sees frames sampled
uniformly over the whole video at 1\,FPS (at most 288, including the first and
last frame) in time-ordered panels of 12, together with the Whisper
transcript of the generated soundtrack. It receives neither the method name,
nor its internal plans, nor the source film. It first lists the plot evidence
and the main breaks, citing frame and transcript identifiers, and then gives
the score. Visual aesthetics alone do not earn credit, and a reasonable omission or
off-screen bridge counts only by its effect on understanding the story. A
video the judge cannot read is not scored as zero. NC is the mean over
scenes.

\noindent\textbf{Dialogue fidelity.}
Dialogue is scored only in the narrative-driven task, on the scenes whose
public input contains dialogue. Whisper \texttt{large-v3} transcribes the
complete soundtrack without access to the ground truth. WER is $(S+D+I)/N$
over one global alignment of the full transcript to the full ground-truth
dialogue, so omitted, extra, and repeated words are all penalized and WER may
exceed 1. A video without an audio track has every reference word deleted and
receives $\mathrm{WER}=1$. WER is averaged with equal weight over the
scenes whose public input contains dialogue.

Speaker attribution is computed on role-matching units of generated speech,
referred to as \emph{turns} below.
Anonymous voice tracks are obtained by speaker diarization, active-speaker
detection provides visual speaking evidence, and
Qwen2.5-Omni~\cite{xu2025qwenomni} identifies the on-screen character from the
public appearance descriptions. A character is assigned to a turn only with
visible speaking evidence or a voice anchor established earlier in the same
video, and a turn is correct only when all its aligned words belong to a line
of the expected character. Verified speaker attribution and speaker evidence are count-weighted over
these role-matching units.
\emph{Verified speaker attribution} (Spk.\ in \cref{tab:main_results_narr}, Verified Spk in \cref{tab:full_results}), the
headline score, divides the correctly attributed turns by all generated
turns, so a turn without speaking evidence earns no credit, as under the
verified-fulfillment credit of the event and state metrics. \emph{Speaker
evidence} is the fraction of generated turns with visible speaking evidence or an established voice anchor.

\paragraph{Audio-visual attribution (AV-Attr).}
We evaluate audio-visual attribution on native diarization
segments for which sufficient evidence is available to
associate a voice identity with an active speaking face.
AV-Attr is the fraction of eligible segments for which
the voice and face identities agree.
We aggregate correct and eligible segment counts across
scenes before computing the ratio.
AV-Attr uses different evaluation units and eligibility criteria from both
turn-level metrics. It measures agreement between voice and active-face identities.

\section{Baseline Details}
\label{sec:supp_baselines}

\noindent\textbf{Shared protocol.}
Each system receives only
the public input of the task, converted to its native input format, and
never sees source frames, source video, or the ground truth. Every video is
scored by the same evaluators with the same thresholds and the same
observation budget. Systems that review or regenerate their own clips keep their native
retry budget, and no additional takes are generated or selected according to
evaluation scores.

\begin{table*}[t]
    \centering
    \caption{Model calls and video inference time per scene, averaged over scenes.
    Call counts include review-driven regeneration and replanning but exclude
    redundant technical retries. Video inference time includes denoising only
    and is reported in minutes.
    $^\S$Input adaptation only.}
    \label{tab:cost}
    \footnotesize
    \setlength{\tabcolsep}{0pt}
    \begin{tabular*}{\linewidth}{@{\extracolsep{\fill}}l c ccc c@{}}
        \toprule
        & & \multicolumn{3}{c}{Calls per scene} & \\
        \cmidrule(lr){3-5}
        Method & Length (s) & LLM & Image & Video & Video inference time (min) \\
        \midrule
        \multicolumn{6}{@{}l}{\textit{Shot-specified task}} \\
        StoryMem~\cite{zhang2025storymem} & 60.1 & 1.7$^\S$ & 0 & 12.6 & 53.3 \\
        HoloCine~\cite{meng2025holocine} & 74.7 & 14.9$^\S$ & 0 & 6.6 & 52.7 \\
        Ours & 94.7 & 85.3 & 12.1 & 51.5 & 279.5 \\
        \midrule
        \multicolumn{6}{@{}l}{\textit{Narrative-driven task}} \\
        ViMax~\cite{vimax2026} & 93.3 & 38.3 & 26.8 & 23.1 & 44.7 \\
        MovieAgent~\cite{wu2025movieagent} & 80.3 & 7.4 & 17.1 & 14.2 & 31.8 \\
        CineCrew~\cite{chen2026cinecrew} & 100.0 & 104.8 & 28.7 & 41.6 & 80.8 \\
        Ours & 102.3 & 294.2 & 25.2 & 46.0 & 364.7 \\
        \bottomrule
    \end{tabular*}
\end{table*}

\noindent\textbf{Shot-specified baselines.}
The two baselines represent the two main paradigms of multi-shot video generation. Both are
fine-tuned from Wan2.2~\cite{wan2025wan} (StoryMem~\cite{zhang2025storymem}
from Wan2.2-I2V and HoloCine~\cite{meng2025holocine} from Wan2.2 14B), with weights trained specifically for their respective conditioning
mechanisms: the keyframe memory of StoryMem and the joint
multi-shot attention of HoloCine. Because these mechanisms
are embedded in the trained weights rather than implemented in an external planning layer,
running either method on MiniMax H3 would require retraining
and would no longer evaluate the published system. We therefore
evaluate each method with its released backbone weights.

\noindent\textbf{Narrative-driven baselines.}
The three baselines, MovieAgent~\cite{wu2025movieagent},
ViMax~\cite{vimax2026}, and CineCrew~\cite{chen2026cinecrew}, are agentic
systems that translate a narrative into a shot plan prior to video generation.
Unlike the shot-specified baselines, their mechanisms operate in the planning
and review layers surrounding the generator and can be paired with any backbone
without retraining. To control for backbone differences on the narrative-driven
task, we evaluate all three agentic baselines on the exact same underlying
models as CineDirector: GPT-6 Astra~\cite{openai2026gpt6astra} for planning
(and review, where applicable), GPT Image 2.5
Sunburst~\cite{openai2026gptimage25sunburst} for reference images, and
MiniMax H3~\cite{minimax2026h3} for video generation, using identical model
versions, resolution, and sampling settings (\cref{tab:toolset}). With the generator
backbone fixed, each system retains its own prompts, shot planning, conditioning
strategy, and review and retry policies.

\noindent\textbf{Model calls and runtime.}
\cref{tab:cost} reports model call counts and video inference time per scene,
averaged over scenes for the shot-specified and narrative-driven tasks.
For each system, we count
successful logical model calls in the generation process leading to the final
video. Technical retries are not counted separately, while review-driven
regeneration and replanning are included. Each call corresponds to one language
or vision-language model request, one generated or edited image, or one generated
video clip or chunk. The LLM calls of StoryMem and HoloCine are used solely for
input adaptation. Video inference time is measured as the cumulative denoising
time reported by the video generator over successful generation calls, excluding
request preparation and queueing. Every system receives the
same target duration with its input, yet the final videos of StoryMem and
HoloCine are shorter than those of CineDirector on the shot-specified task.
Length does not add credit by itself, because every requirement is scored
within the shot or event that realizes it and the observation budget per
requirement is the same for every system, but a shot rendered too briefly
leaves less room for an action to complete.

\noindent\textbf{Generation cost.}
On the narrative-driven task, CineDirector makes 1.11$\times$
as many video calls as CineCrew but incurs 4.51$\times$ the
cumulative denoising time (\cref{tab:cost}).
The difference is largely attributable to the average denoising
time per call (7.93 vs.\ 1.94 minutes).
In the available logs, CineCrew requests clips averaging 4.14\,s
using frame-conditioned generation, whereas CineDirector uses both
frame-conditioned and reference-conditioned generation, with individual
requests reaching 14.375\,s (345 frames).
Rejected candidates also incur denoising costs without
contributing to the final video duration.

\FloatBarrier
\section{Additional Results}
\label{sec:supp_results}

\begin{table*}[t]
    \centering
    \caption{All metrics on CineBench. Metrics are averaged over applicable
    scenes, except Verified Spk, Speaker evidence, and AV-Attr, which are
    computed from counts aggregated across scenes: role-matching units for
    Verified Spk and Speaker evidence, and eligible native diarization
    segments for AV-Attr (\cref{sec:supp_metrics}).
    (a) and (b) are not
    comparable. WER may exceed 1, and NC is on a 0--5 scale. $\ast$: conditional
    on eligible native diarization segments. \textbf{Bold}/\underline{underline}:
    best/second best.}
    \label{tab:full_results}
    \footnotesize
    \begin{minipage}[t]{0.43\textwidth}
    \centering
    \subcaption{Shot-specified generation}\label{tab:full_results_a}
    \begin{tabular*}{\linewidth}{@{\extracolsep{\fill}}lccc@{}}
        \toprule
        Metric & \makecell{Story-\\Mem~\cite{zhang2025storymem}} & \makecell{Holo-\\Cine~\cite{meng2025holocine}} & Ours \\
        \midrule
        \multicolumn{4}{@{}l}{\emph{Visual quality}} \\
        \quad Aest.$\uparrow$ & \underline{0.5699} & 0.5499 & \textbf{0.5954} \\
        \quad Imaging$\uparrow$ & \underline{0.6961} & 0.5843 & \textbf{0.7226} \\
        \quad Motion$\uparrow$ & \underline{0.9874} & 0.9866 & \textbf{0.9940} \\
        \quad Flicker$\uparrow$ & 0.9696 & \underline{0.9767} & \textbf{0.9857} \\
        \quad Jitter$\uparrow$ & \underline{0.8891} & 0.8676 & \textbf{0.9507} \\
        \multicolumn{4}{@{}l}{\emph{Visual consistency}} \\
        \quad Char.\ Comp.$\uparrow$ & \underline{0.9042} & 0.8617 & \textbf{0.9737} \\
        \quad Char.\ Intra$\uparrow$ & \underline{0.7784} & 0.7760 & \textbf{0.8407} \\
        \quad Char.\ Inter$\uparrow$ & \underline{0.6712} & 0.6250 & \textbf{0.7445} \\
        \quad Obj.\ Comp.$\uparrow$ & \underline{0.8460} & 0.8251 & \textbf{0.9103} \\
        \quad Obj.\ Intra$\uparrow$ & \underline{0.8841} & 0.8710 & \textbf{0.8903} \\
        \quad Obj.\ Inter$\uparrow$ & 0.8046 & \textbf{0.8270} & \underline{0.8076} \\
        \quad Env.\ Comp.$\uparrow$ & \underline{0.9650} & 0.9535 & \textbf{0.9986} \\
        \quad Env.\ Intra$\uparrow$ & 0.9635 & \textbf{0.9653} & \underline{0.9639} \\
        \quad Env.\ Inter$\uparrow$ & \underline{0.9265} & \textbf{0.9309} & 0.9198 \\
        \multicolumn{4}{@{}l}{\emph{Text--video alignment}} \\
        \quad Global$\uparrow$ & 0.2507 & \textbf{0.2622} & \underline{0.2617} \\
        \quad Single-shot$\uparrow$ & 0.2332 & \underline{0.2333} & \textbf{0.2391} \\
        \multicolumn{4}{@{}l}{\emph{Event fidelity}} \\
        \quad EC$\uparrow$ & \underline{0.7578} & 0.7460 & \textbf{0.9156} \\
        \quad TD$\uparrow$ & \underline{0.5443} & 0.4161 & \textbf{0.8443} \\
        \multicolumn{4}{@{}l}{\emph{State consistency}} \\
        \quad STA$\uparrow$ & \underline{0.5167} & 0.3916 & \textbf{0.6579} \\
        \quad SP$\uparrow$ & \underline{0.3256} & 0.2026 & \textbf{0.5705} \\
        \quad SVI$\downarrow$ & 0.0332 & \underline{0.0238} & \textbf{0.0073} \\
        \bottomrule
    \end{tabular*}
    \end{minipage}\hfill
    \begin{minipage}[t]{0.53\textwidth}
    \centering
    \subcaption{Narrative-driven generation}\label{tab:full_results_b}
    \begin{tabular*}{\linewidth}{@{\extracolsep{\fill}}lcccc@{}}
        \toprule
        Metric & \makecell{ViMax\\\cite{vimax2026}} & \makecell{Movie-\\Agent~\cite{wu2025movieagent}} & \makecell{Cine-\\Crew~\cite{chen2026cinecrew}} & Ours \\
        \midrule
        \multicolumn{5}{@{}l}{\emph{Visual quality}} \\
        \quad Aest.$\uparrow$ & 0.5940 & \textbf{0.6046} & \underline{0.6016} & 0.5992 \\
        \quad Imaging$\uparrow$ & \underline{0.7208} & 0.7197 & 0.7117 & \textbf{0.7364} \\
        \quad Motion$\uparrow$ & 0.9954 & 0.9955 & \textbf{0.9957} & \underline{0.9956} \\
        \quad Flicker$\uparrow$ & 0.9912 & 0.9913 & \textbf{0.9936} & \underline{0.9916} \\
        \quad Jitter$\uparrow$ & 0.9820 & \textbf{0.9864} & \underline{0.9829} & 0.9755 \\
        \multicolumn{5}{@{}l}{\emph{Visual consistency}} \\
        \quad Char.\ Comp.$\uparrow$ & 1.0000 & 1.0000 & 1.0000 & 1.0000 \\
        \quad Char.\ Intra$\uparrow$ & \textbf{0.8896} & \underline{0.8838} & 0.8789 & 0.8602 \\
        \quad Char.\ Inter$\uparrow$ & 0.6976 & 0.6608 & \underline{0.7170} & \textbf{0.7406} \\
        \quad Obj.\ Comp.$\uparrow$ & 0.9902 & \textbf{1.0000} & 0.9706 & \textbf{1.0000} \\
        \quad Obj.\ Intra$\uparrow$ & 0.9099 & \underline{0.9346} & \textbf{0.9382} & 0.9144 \\
        \quad Obj.\ Inter$\uparrow$ & \underline{0.8381} & 0.7903 & 0.8090 & \textbf{0.8704} \\
        \quad Env.\ Comp.$\uparrow$ & 1.0000 & 1.0000 & 1.0000 & 1.0000 \\
        \quad Env.\ Intra$\uparrow$ & 0.9715 & 0.9730 & \textbf{0.9774} & \underline{0.9741} \\
        \quad Env.\ Inter$\uparrow$ & 0.9207 & 0.9196 & \textbf{0.9292} & \underline{0.9233} \\
        \multicolumn{5}{@{}l}{\emph{Event fidelity}} \\
        \quad EC$\uparrow$ & 0.6524 & 0.6278 & \underline{0.7031} & \textbf{0.9383} \\
        \quad EO$\uparrow$ & \underline{0.7094} & 0.5179 & 0.6834 & \textbf{0.8799} \\
        \quad CC$\uparrow$ & \underline{0.7000} & 0.5000 & 0.6000 & \textbf{0.9000} \\
        \multicolumn{5}{@{}l}{\emph{State consistency}} \\
        \quad STA$\uparrow$ & \underline{0.5315} & 0.3912 & 0.4799 & \textbf{0.6966} \\
        \quad SP$\uparrow$ & 0.2250 & 0.1833 & \underline{0.3667} & \textbf{0.4917} \\
        \quad SVI$\downarrow$ & \textbf{0.0000} & 0.0139 & 0.0324 & \textbf{0.0000} \\
        \multicolumn{5}{@{}l}{\emph{Narrative coherence}} \\
        \quad NC$\uparrow$ & \underline{4.10} & 3.70 & 3.90 & \textbf{4.80} \\
        \multicolumn{5}{@{}l}{\emph{Dialogue fidelity}} \\
        \quad WER$\downarrow$ & \textbf{0.0729} & 0.2161 & 0.8005 & \underline{0.0964} \\
        \quad Verified Spk$\uparrow$ & 0.0729 & \underline{0.0809} & 0.0605 & \textbf{0.2092} \\
        \quad Speaker evidence$\uparrow$ & 0.0933 & \underline{0.1272} & 0.0996 & \textbf{0.3323} \\
        \quad AV-Attr$^{\ast}\uparrow$ & 0.7826 & 0.7915 & \underline{0.8152} & \textbf{0.8829} \\
        \bottomrule
    \end{tabular*}
    \end{minipage}
\end{table*}

\cref{tab:full_results} lists every metric of the shot-specified task
(\cref{tab:full_results_a}) and the narrative-driven task
(\cref{tab:full_results_b}).

\noindent\textbf{Radar aggregation.}
\Cref{tab:main_results_shot,tab:main_results_narr} report a subset of
the metrics, whereas each axis of \cref{fig:radar} summarizes one complete
metric family of \cref{tab:full_results}: visual quality, visual consistency,
event fidelity, and state consistency in both tasks, text--video alignment in
the shot-specified task, and narrative coherence and dialogue fidelity in the
narrative-driven task. Visual quality averages its five metrics, and visual
consistency averages the character, object, and environment types, each taken
as the unweighted mean of its three components in \cref{tab:full_results}
(completeness, Intra, and Inter). In the other families every metric is
first divided by the best system on that metric within the task, and the
results are averaged. Event fidelity averages EC and TD, or EC, EO, and CC.
State consistency averages STA, SP, and SVI, text--video alignment averages
Global and Single-shot, and dialogue fidelity averages $\max(0,1-\mathrm{WER})$
and verified speaker attribution. SVI enters as
$-\log_{10}(\mathrm{SVI}+0.005)$, so that violation rates are compared by
order of magnitude and larger is better. Each family score is then divided by
that of the best system, which places the best system on the outer ring, and
every axis is linear from 0 at the center to 1 at the outer ring.

\subsection{Entity Consistency, Alignment, and Dialogue}
\label{sec:supp_result_details}

\noindent\textbf{Entity consistency.}
On the shot-specified task, the performance advantage of CineDirector on objects and environments
comes from completeness: it renders required entities that the baselines
omit (\cref{tab:full_results_a}). Its inter-shot similarity
of objects and environments is slightly below that of joint generation
(0.808 and 0.920 against 0.827 and 0.931 for HoloCine), because joint
attention over all shots keeps the appearance of whatever it renders close
across cuts. It also leads single-shot alignment (0.239 against at most
0.233).

\noindent\textbf{Dialogue.}
CineDirector ranks second to ViMax in WER (0.0964 against 0.0729). It provides
speaker evidence for 108 of its 325 turns (0.332), $2.6\times$ that of the best baseline
(44 of 346, 0.127). On eligible native diarization segments, its voice and
active-face identities agree most often (AV-Attr 0.883 against at most 0.815). The high WER of CineCrew does not come
from missing audio. Its transcripts contain the required lines, but many of
them are spoken more than once, and the repeated and additional speech counts
as insertions under the global alignment of \cref{sec:supp_metrics}. On the
scenes with dialogue, insertions amount to 0.59 of the reference words
for CineCrew against at most 0.06 for the other systems,
while its substitutions and deletions are comparable to theirs. In the
campsite scene, for instance, several lines are each heard two or three times
in succession.

\subsection{State Outcomes}
\label{sec:supp_state_outcomes}

\begin{figure}[t]
    \centering
    \includegraphics[width=\linewidth]{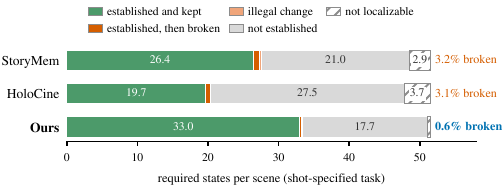}
    \caption{Outcomes of the 1,544 required atomic states per
    method, averaged over 30 shot-specified scenes.
    Gray includes confirmed failures and unverified states
    without a confirmed illegal change.
    An illegal change is classified as \emph{established, then broken}
    if the state was previously established, and as
    \emph{illegal change} otherwise.
    Hatching indicates unlocalized windows.
    These categories describe state trajectories.}
    \label{fig:state_outcomes}
\end{figure}

Scene-level scores combine states that are never verified as established
with those established and later contradicted. \cref{fig:state_outcomes} separates the two for the
required atomic states of the shot-specified task. Per scene, CineDirector
establishes 33.2 of them on average, compared to 27.3 for StoryMem and 20.3 for
HoloCine, and later breaks 0.20, compared to 0.87 and 0.63. These correspond to
breakage rates of 3.2\% and 3.1\% for the baselines versus 0.6\% for CineDirector. Neither baseline keeps any record of states: StoryMem carries
keyframes that preserve how entities look, and HoloCine attends jointly to
all shots, so neither can notice that a later shot contradicts a state an
earlier one established. CineDirector checks every unit against the states
already verified in memory and rejects a unit that contradicts one. The
ablation of \cref{sec:exp_ablation} isolates the contribution of
writing memory from observation on a fixed backbone.

The required atomic states come from the
30 scenes of the shot-specified task, 12 to 94 per scene and 51.5 on
average. Outcome counts are reported as per-scene means; breakage rates
pool the broken states over the established states across all 30 scenes. SP checks 4.2 of these states per scene, on average over the 14 scenes
in which persistence applies, over the two halves of their holding phase.
Of the persistence states it establishes, CineDirector loses 4 in the early
or late half, against 6 lost by StoryMem and 9 by HoloCine. The two
failure modes appear in \cref{fig:state_cases}: in campsite Shot~7
all three systems complete the event, so EC credits them alike, but the man depicted by HoloCine parts his joined hands in the late half, which STA credits, SP halves, and
SVI records as a violation. In Shot~8 the man depicted by StoryMem is already beside the
tent when the shot opens, so the state is never established and SVI does not
count it.

\section{Ablation Variants}
\label{sec:supp_ablation}

The ablation of \cref{sec:exp_ablation} runs on 15 randomly sampled scenes of
the narrative-driven task with the backbone fixed. The same 15 scenes are
used for every variant, including the full system. Every variant keeps the
review of each unit and removes one mechanism.
\emph{W/o Obs.-Grounded Memory} still lets review decide acceptance, but
writes $S_k$, $C_k$, and $D_k$ from the plan of the accepted unit instead of
from its observations.
\emph{W/o Local Repair} removes rejection and repair: the first candidate of
each unit whose video decodes and whose review output is well-formed is committed,
even when review finds a violation or no progress, without regeneration,
re-cutting, or replanning. Memory is still written from the review of this
candidate, so only what review verifies enters $S_k$, $C_k$, and $D_k$.
\emph{W/o Unit Layer} generates each shot in one call and accepts it only if
all of its events and dialogue are completed in that call. A rejected shot is
regenerated within the same per-shot attempt budget as in the full system.
A shot that exhausts this budget is closed as incomplete, its events and lines stay
unverified, and generation moves on to the next shot.
\emph{W/o Shot Revision} freezes the initial shot layer, so a pending event
can only advance in a shot whose original plan contains it. Its effect on
events is small (EC and EO within 2\%), whereas STA and SP fall, which
suggests that moving a pending event matters more for staging its effects
than for completing it.

\section{Qualitative Results}
\label{sec:supp_qualitative}

\subsection{Selected Comparisons}
\label{sec:supp_selected}

\newcommand{\CDlabelWidth}{46pt}
\newcommand{\CDgap}{1.6pt}
\newcommand{\CDpanelGap}{9pt}
\newcommand{\CDimageWidth}{\dimexpr\linewidth-\CDlabelWidth\relax}
\newcommand{\CDpanelWidth}{\dimexpr(\CDimageWidth-\CDpanelGap)/2\relax}
\newcommand{\CDframeWidth}[1]{\dimexpr(\CDimageWidth-.01pt-\CDgap*(#1-1))/#1\relax}
\newcommand{\CDmethod}[1]{\makebox[\CDlabelWidth][l]{\footnotesize #1}}
\newcommand{\CDcenter}[1]{\raisebox{\dimexpr-.5\height+.5ex\relax}{#1}}
\newcommand{\CDrowGap}{\par\nointerlineskip\vspace{2pt}}
\newcommand{\CDrule}{\par\vspace{9pt}{\color{black!35}\hrule height .4pt}\vspace{8pt}}
\newcommand{\CDtext}{\fontsize{8.5}{10}\selectfont}
\newcommand{\CDhead}[4]{%
  \noindent\makebox[\CDlabelWidth][l]{\normalsize\bfseries (#1)}%
  {\normalsize\bfseries #2}\hfill{\footnotesize #3}\par
  \vspace{2pt}%
  \noindent\hspace*{\CDlabelWidth}%
  \parbox[t]{\CDimageWidth}{\raggedright\CDtext #4\strut}\par
  \vspace{5pt}}
\newcommand{\CDcolumn}[2]{\makebox[\CDframeWidth{#1}][c]{\footnotesize #2}}
\newcommand{\CDfourLabels}[4]{%
  \noindent\hspace*{\CDlabelWidth}%
  \CDcolumn{4}{#1}\hspace{\CDgap}\CDcolumn{4}{#2}\hspace{\CDgap}%
  \CDcolumn{4}{#3}\hspace{\CDgap}\CDcolumn{4}{#4}\par\vspace{2pt}}
\newcommand{\CDtimeLabels}{%
  \noindent\hspace*{\CDlabelWidth}%
  \CDcolumn{6}{1/12}\hspace{\CDgap}\CDcolumn{6}{3/12}\hspace{\CDgap}%
  \CDcolumn{6}{5/12}\hspace{\CDgap}\CDcolumn{6}{7/12}\hspace{\CDgap}%
  \CDcolumn{6}{9/12}\hspace{\CDgap}\CDcolumn{6}{11/12}\par\vspace{2pt}}
\newcommand{\CDrow}[3]{%
  \begingroup
  \def\CDframe##1{\includegraphics[width=\CDframeWidth{#3}]{#1_##1.jpg}}%
  \noindent\CDmethod{#2}\CDcenter{%
    \CDframe{1}\hspace{\CDgap}\CDframe{2}\hspace{\CDgap}%
    \CDframe{3}\hspace{\CDgap}\CDframe{4}%
    \ifnum#3>4\relax\hspace{\CDgap}\CDframe{5}\fi
    \ifnum#3>5\relax\hspace{\CDgap}\CDframe{6}\fi}\par
  \endgroup}
\newcommand{\CDnarrRows}[2]{%
  \CDrow{#1vimax}{ViMax}{#2}\CDrowGap
  \CDrow{#1movieagent}{MovieAgent}{#2}\CDrowGap
  \CDrow{#1cinecrew}{CineCrew}{#2}\CDrowGap
  \CDrow{#1ours}{\textbf{Ours}}{#2}}
\newcommand{\CDshotRows}[2]{%
  \CDrow{figures/gallery/s10/scene_#1_storymem}{StoryMem}{#2}\CDrowGap
  \CDrow{figures/gallery/s10/scene_#1_holocine}{HoloCine}{#2}\CDrowGap
  \CDrow{figures/gallery/s10/scene_#1_ours}{\textbf{Ours}}{#2}}
\newcommand{\CDpair}[2]{%
  \noindent\hspace*{\CDlabelWidth}%
  \parbox[t]{\CDpanelWidth}{\raggedright #1\strut}\hspace{\CDpanelGap}%
  \parbox[t]{\CDpanelWidth}{\raggedright #2\strut}\par}
\newcommand{\CDpairHead}[4]{%
  \CDpair{\small\bfseries #1}{\small\bfseries #2}\vspace{2pt}%
  \CDpair{\CDtext #3}{\CDtext #4}\vspace{4pt}}
\newcommand{\CDtriplet}[2]{%
  \begingroup
  \def\CDone##1{\includegraphics[width=\dimexpr(\CDpanelWidth-\CDgap*2)/3\relax]{figures/qualitative_directed/#1_#2_##1.jpg}}%
  \CDone{1}\hspace{\CDgap}\CDone{2}\hspace{\CDgap}\CDone{3}%
  \endgroup}
\newcommand{\CDverified}{\textcolor{teal!65!black}{\textbf{verified}}}
\newcommand{\CDverdict}[1]{\makebox[\CDpanelWidth][c]{\footnotesize\textcolor{black!75}{#1}}}
\newcommand{\CDstateRow}[6]{%
  \noindent\CDmethod{#1}\CDcenter{%
    \CDtriplet{#3}{#2}\hspace{\CDpanelGap}\CDtriplet{#4}{#2}}\par
  \nointerlineskip\vspace{2pt}%
  \noindent\hspace*{\CDlabelWidth}%
  \CDverdict{#5}\hspace{\CDpanelGap}\CDverdict{#6}\par\vspace{1.5pt}}
\newenvironment{CDgrid}[1][\linewidth]{%
  \centering\begin{minipage}{#1}%
  \setlength{\parindent}{0pt}\setlength{\parskip}{0pt}\footnotesize
}{\end{minipage}\par}

\begin{figure*}[!t]
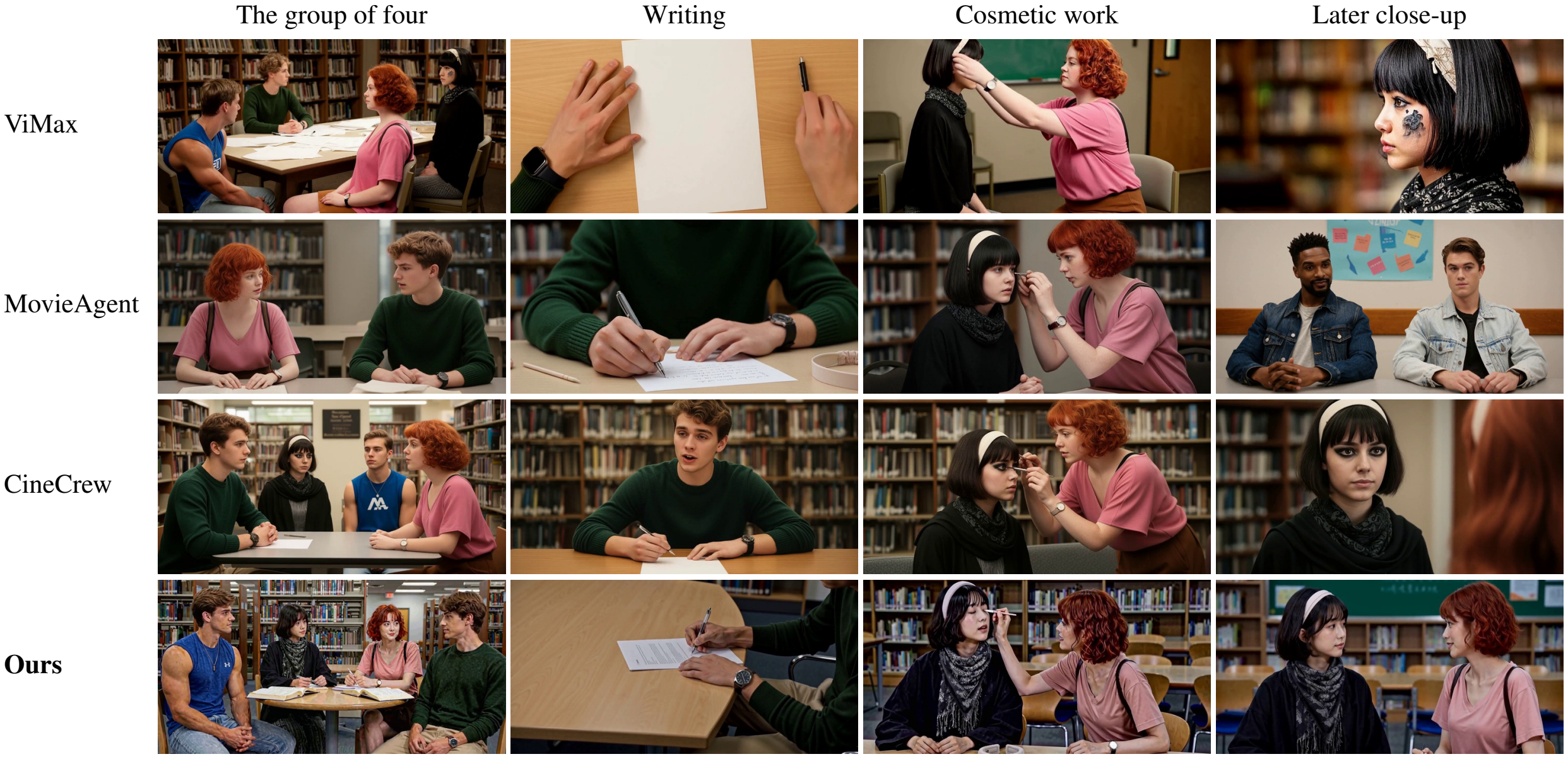

\begin{CDgrid}[.936\linewidth]
\CDhead{a}{Office sale}{Event-aligned frames}%
  {\textit{Input excerpt.} ``\ldots\ opens it to display wristwatches \ldots\ The desk man offers banknotes, and the visitor takes the money and rises to move away \ldots''}
\CDfourLabels{Display}{Examination}{Payment}{Departure with the money}
\CDnarrRows{figures/qualitative_b33/}{4}
\CDrule
\CDhead{b}{Library}{Event-aligned frames}%
  {\textit{Input excerpt.} ``Four young people discuss their papers, and the green-sweatered man agrees to write for the group. The red-haired woman works with a cosmetic tool beside the dark-haired woman's eye \ldots''}
\CDfourLabels{The group of four}{Writing}{Cosmetic work}{Later close-up}
\CDnarrRows{figures/qualitative_b31/}{4}
\end{CDgrid}
\caption{Narrative-driven comparisons. Each column shows frames selected for the same story beat across systems.}
\label{fig:qualitative_narrative}
\end{figure*}

\begingroup
\widowpenalty=10000
\brokenpenalty=10000
In the office sale of \cref{fig:qualitative_narrative}(a), every system
reaches the payment, and the systems differ mainly in whether the same two
characters carry the scene through it. In CineCrew the open watch
case is first shown in an insert held by hands in a suit sleeve that matches
neither the visitor nor the desk man. CineDirector stages the display, the
examination, the hand-over of the banknotes, and the visitor turning away with
them, in the order the narrative requires. In the library scene of
\cref{fig:qualitative_narrative}(b), all systems show the writing and the
cosmetic work. ViMax draws a dark pattern on the cheek of the dark-haired woman in
a close-up that no other shot carries, and MovieAgent cuts to two young men in
denim jackets who match none of the four characters. CineCrew and CineDirector keep
the four characters recognizable throughout, and CineDirector shows the group, then the
writing and the cosmetic work with the headband in place, which is the order
the narrative requires.\par
\endgroup

\begin{figure*}[!t]
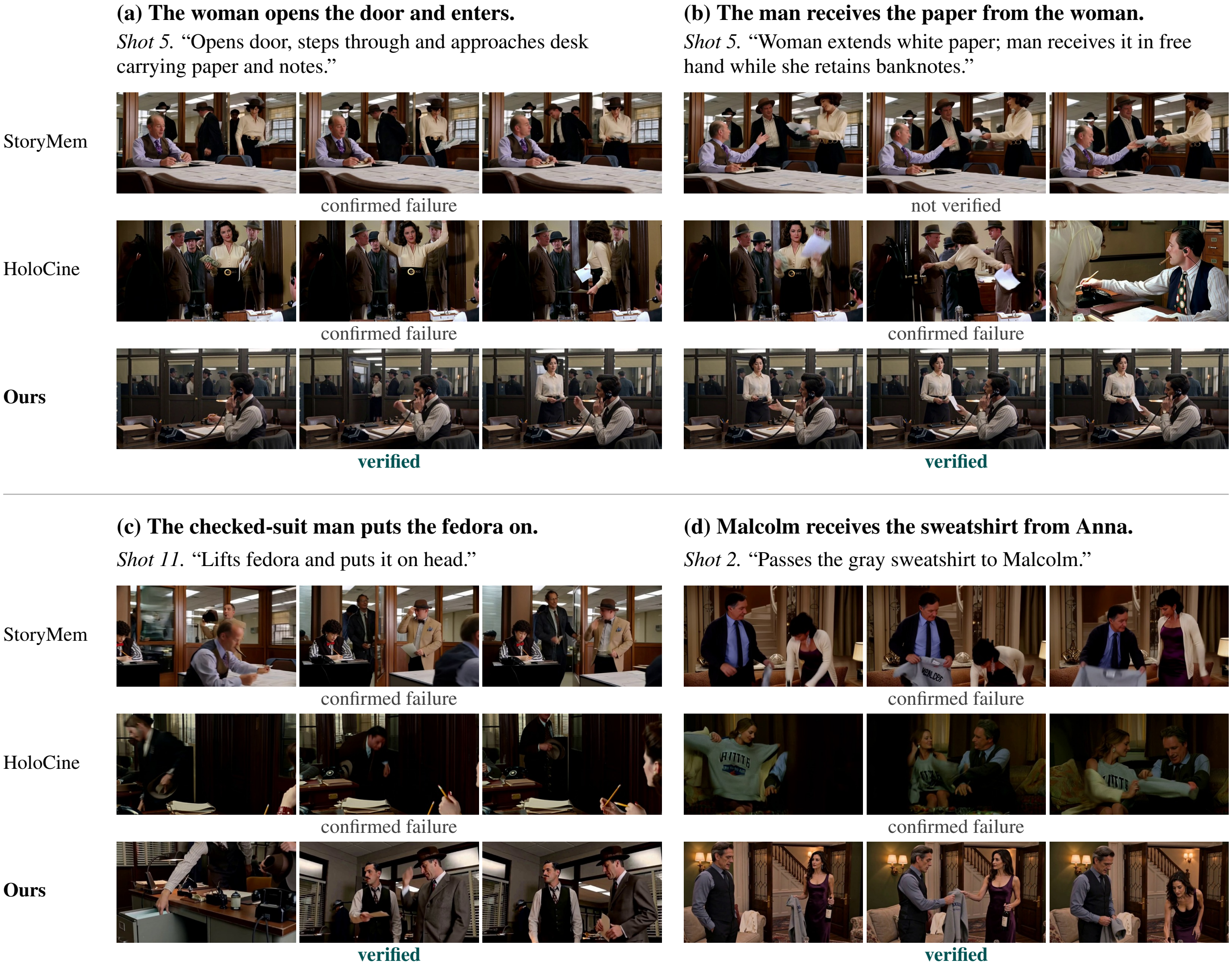

\begin{CDgrid}
\CDpairHead
  {(a) The woman opens the door and enters.}
  {(b) The man receives the paper from the woman.}
  {\textit{Shot 5.} ``Opens door, steps through and approaches desk carrying paper and notes.''}
  {\textit{Shot 5.} ``Woman extends white paper; man receives it in free hand while she retains banknotes.''}
\CDstateRow{StoryMem}{storymem}{A0041_door_open_entry}{A0041_paper_transfer}{confirmed failure}{not verified}\CDrowGap
\CDstateRow{HoloCine}{holocine}{A0041_door_open_entry}{A0041_paper_transfer}{confirmed failure}{confirmed failure}\CDrowGap
\CDstateRow{\textbf{Ours}}{ours}{A0041_door_open_entry}{A0041_paper_transfer}{\CDverified}{\CDverified}
\CDrule
\CDpairHead
  {(c) The checked-suit man puts the fedora on.}
  {(d) Malcolm receives the sweatshirt from Anna.}
  {\textit{Shot 11.} ``Lifts fedora and puts it on head.''}
  {\textit{Shot 2.} ``Passes the gray sweatshirt to Malcolm.''}
\CDstateRow{StoryMem}{storymem}{A0041_hat_support}{A0064_sweater_received}{confirmed failure}{confirmed failure}\CDrowGap
\CDstateRow{HoloCine}{holocine}{A0041_hat_support}{A0064_sweater_received}{confirmed failure}{confirmed failure}\CDrowGap
\CDstateRow{\textbf{Ours}}{ours}{A0041_hat_support}{A0064_sweater_received}{\CDverified}{\CDverified}
\end{CDgrid}
\caption{Shot-specified task in the office (a)--(c) and living room (d).
In StoryMem, it is unclear whether the man takes the paper in (b) (\emph{not verified}).
In (c), the wrong subject puts on the fedora (\emph{confirmed failure}).}
\label{fig:directed_shot}
\end{figure*}

\begin{figure*}[!t]
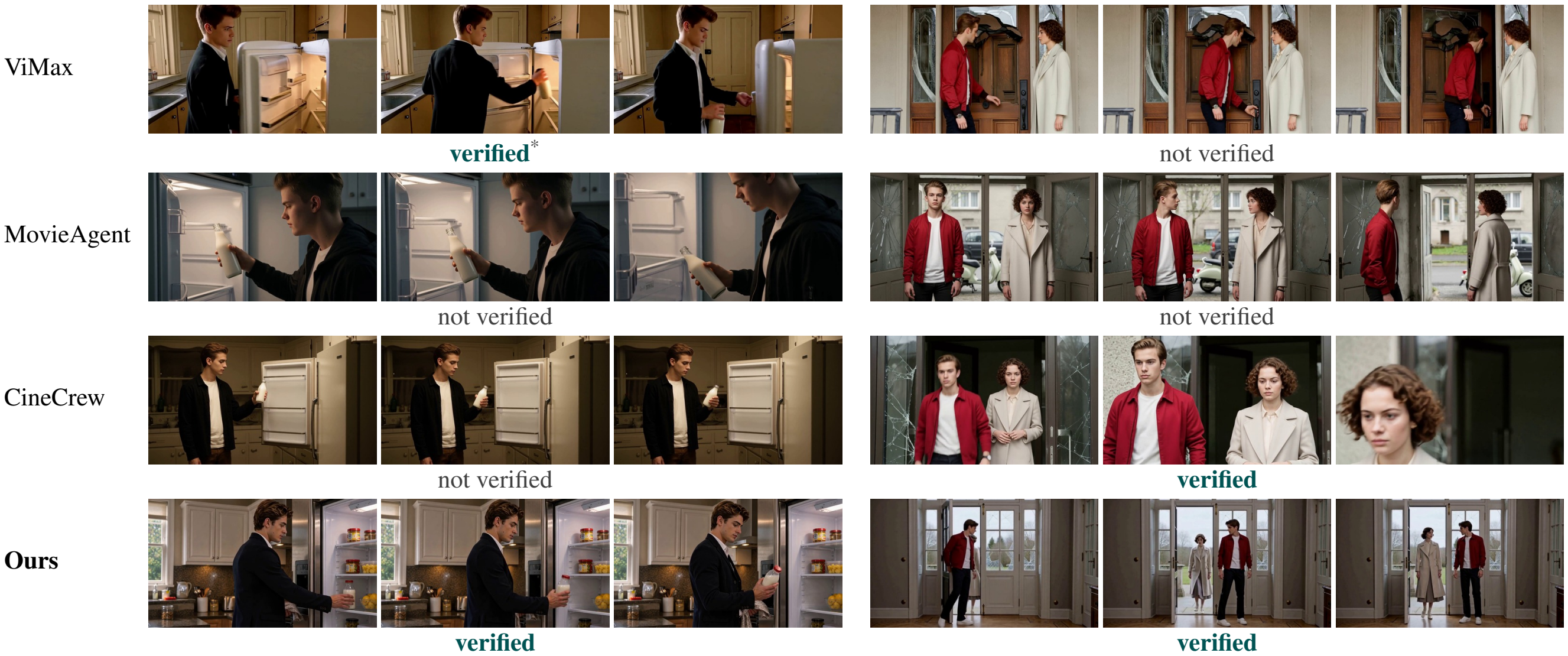

\begin{CDgrid}
\CDpairHead
  {(a) The man takes a bottle from the refrigerator.}
  {(b) The pale-coated woman moves through the doorway.}
  {\textit{Input excerpt.} ``\ldots\ Later in a kitchen, the white-shirted man, now wearing a dark jacket, wipes himself with a cloth, retrieves a bottle of white liquid from the refrigerator and holds it tilted at his mouth. \ldots''}
  {\textit{Input excerpt.} ``\ldots\ the red-jacketed man opens the door enough for passage, and he and the pale-coated woman move through the doorway area. \ldots''}
\CDstateRow{ViMax}{vimax}{B35_bottle_retrieve}{S9b_B37_woman_pass}{\CDverified\textsuperscript{*}}{not verified}\CDrowGap
\CDstateRow{MovieAgent}{movieagent}{B35_bottle_retrieve}{S9b_B37_woman_pass}{not verified}{not verified}\CDrowGap
\CDstateRow{CineCrew}{cinecrew}{B35_bottle_retrieve}{S9b_B37_woman_pass}{not verified}{\CDverified}\CDrowGap
\CDstateRow{\textbf{Ours}}{ours}{B35_bottle_retrieve}{S9b_B37_woman_pass}{\CDverified}{\CDverified}
\end{CDgrid}
\caption{Narrative-driven task in the kitchen (a) and doorway (b). Each excerpt quotes the public narrative.
Panel (b) uses frames supplied to the evaluator.
\textsuperscript{*}Manual review of the full ViMax video in (a) confirmed the retrieval.
The reported scores retain the original verdict of \emph{not verified}.}
\label{fig:directed_narr_more}
\end{figure*}

\begingroup
\widowpenalty=10000
\noindent\textbf{Directed comparisons.}
\cref{fig:directed_shot,fig:directed_narr_more} compare required state
transitions. Within each panel, each row shows three frames in chronological
order from the evaluation window. As defined in \cref{sec:supp_metrics},
the evaluator assigns \emph{verified} when the evidence confirms that the
video shows the required transition and \emph{confirmed failure} when it
confirms that the video omits it. If a valid review supports neither
conclusion, the verdict is \emph{not verified}. Both \emph{confirmed failure}
and \emph{not verified} receive zero credit. We exclude cases of
\emph{review failure} from the denominator.\par
\endgroup

In the shot-specified office scene (\cref{fig:directed_shot}(a)),
StoryMem shows the woman already standing by the desk, and HoloCine
shows her in the open doorway. CineDirector shows her opening the door
and entering. In (b), the man in StoryMem reaches for the paper, but it
is unclear whether he takes it. HoloCine does not show him receiving
the paper, while CineDirector shows him taking it with his free hand.
In (c), StoryMem places the fedora on a different man, while
the man depicted by HoloCine keeps the hat in his hands.
In the living room (d), Malcolm already holds the sweatshirt in
StoryMem's first frame. In HoloCine, Anna holds it in front of her.
Only CineDirector shows Anna handing the sweatshirt to Malcolm.\par

On the narrative-driven task (\cref{fig:directed_narr_more}), each required
state is specified only in the narrative text and each system decides how to
stage it. In the kitchen scene (a), ViMax and CineDirector both show the man
reaching into the refrigerator, grasping a bottle of white liquid, and
taking it out. In the MovieAgent and CineCrew videos, the man already
holds the bottle in the first selected frame. The evaluator could not
verify the retrieval in either video.
In the doorway scene (b), ViMax shows the pale-coated woman beside the
jamb, and MovieAgent shows her turning at the open doorway; the sampled
evidence does not verify her passage. CineCrew and CineDirector both
show her advancing through the doorway and are verified for this
requirement.\par

\begin{figure*}[p]
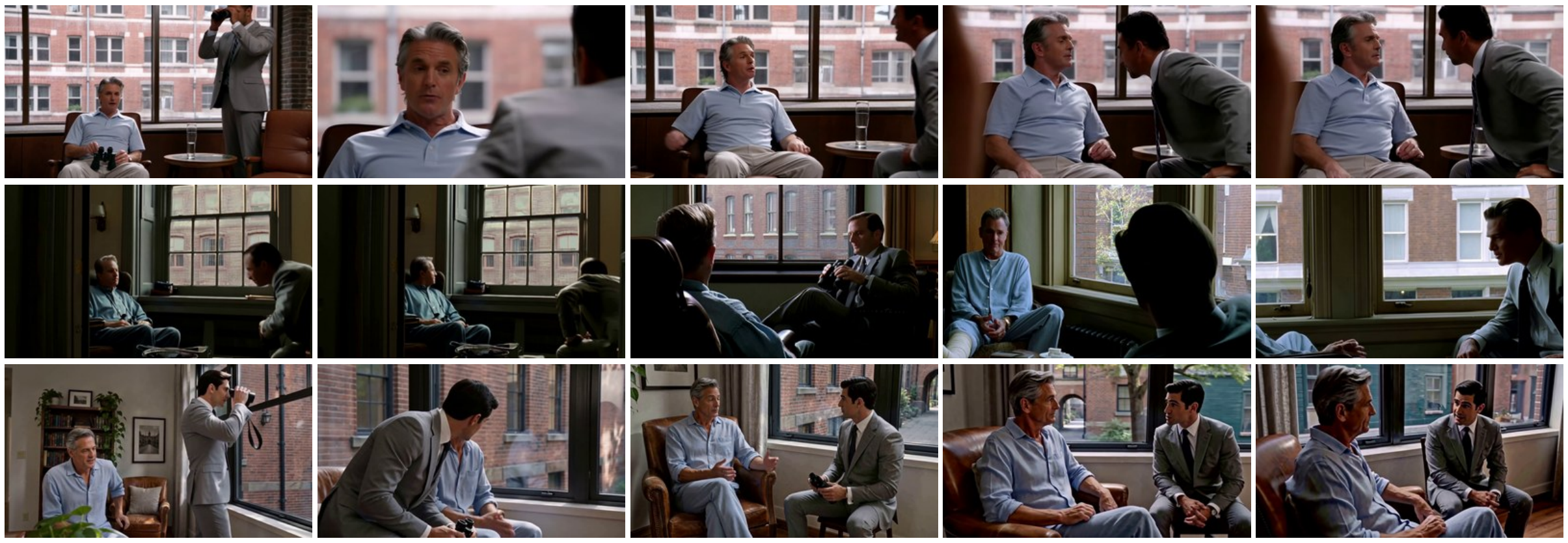

\begin{CDgrid}\normalsize
\CDhead{a}{Oil-field work site}{6 of 16 shots}%
  {At an oil-field work site, the seated hoodie-wearing man and plaid-shirted man have a conversation that becomes confrontational over responsibility and their different lives.}
\CDshotRows{0027}{6}
\CDrule
\CDhead{b}{Terrace confrontation}{6 of 21 shots}%
  {During a terrace confrontation, the white-shirted man forces the dark-leather-jacketed man backward over a parapet before withdrawing and allowing him to rise.}
\CDshotRows{0035}{6}
\CDrule
\CDhead{c}{Binoculars in the apartment}{All 5 shots}%
  {In Jeff's daylight apartment, Doyle examines the neighboring apartments through binoculars while wheelchair-bound Jeff raises his suspicions of murder.}
\CDshotRows{0044}{5}
\end{CDgrid}
\caption{Further examples on the shot-specified task. Each column shows
the midpoint of the same specified shot across systems. We show six shots
in (a) and (b) and all five in (c), following \cref{sec:supp_gallery}.}
\label{fig:gallery_shot}
\end{figure*}

\begin{figure*}[p]
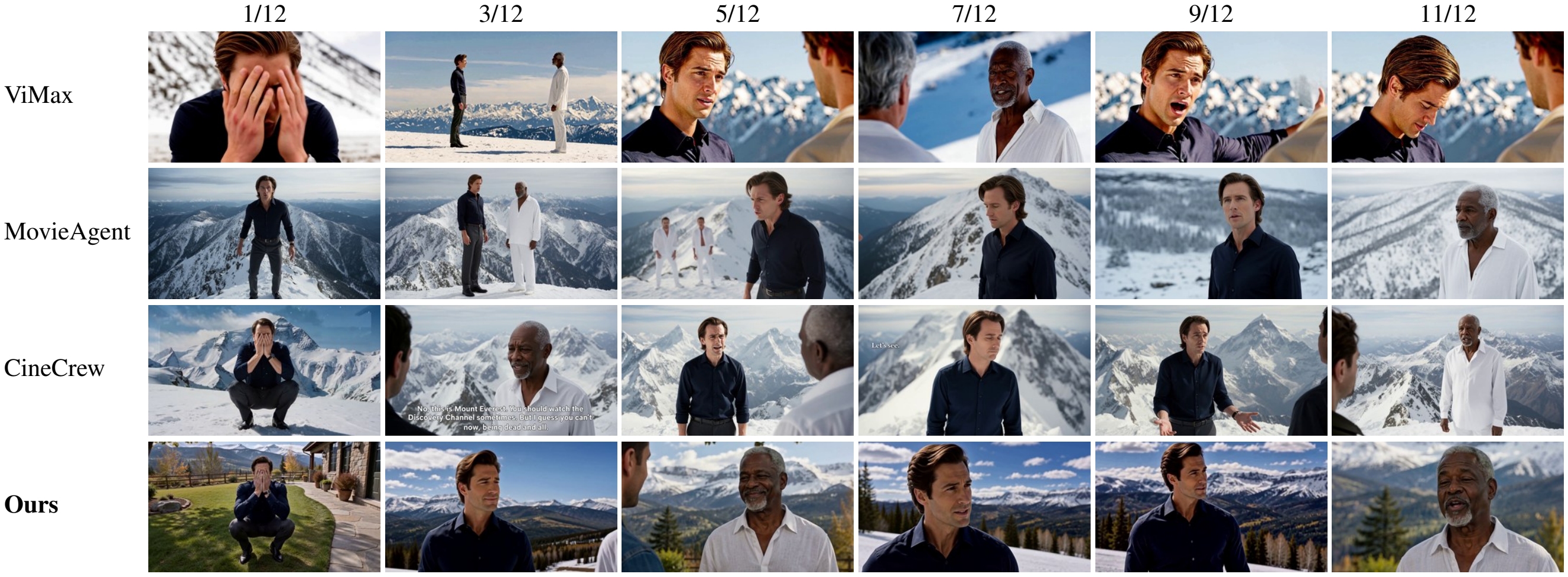

\begin{CDgrid}
\CDhead{a}{Farewell at the house}{Relative time}%
  {\textit{Input excerpt.} ``At the house entrance, the woman in a red cardigan and the man in a tan blazer share an affectionate farewell, including his kiss on her forehead. \ldots''}
\CDtimeLabels
\CDnarrRows{figures/gallery/s11/scene_0028_}{6}
\CDrule
\CDhead{b}{Yard and snowy ridge}{Relative time}%
  {\textit{Input excerpt.} ``A dark-shirted man moves into a yard and crouches with his face covered; the setting gives way to a snowy ridge, where he uncovers his face, stands and encounters an older man dressed in white. \ldots''}
\CDtimeLabels
\CDnarrRows{figures/gallery/s11/scene_0039_}{6}
\end{CDgrid}
\caption{Further examples on the narrative-driven task. Each column shows the same fraction of elapsed video time across systems. The frames are sampled at the midpoints of six equal intervals, following \cref{sec:supp_gallery}.}
\label{fig:gallery_narr}
\end{figure*}

\subsection{Further Examples}
\label{sec:supp_gallery}

The examples in \cref{sec:supp_selected} focus on specific
events and states. \cref{fig:gallery_shot,fig:gallery_narr} show how
each scene unfolds across the full video. Each row shows one
system's output. We select frames using a fixed sampling rule
for each task, independent of the generated content.

\medskip
\noindent\textbf{Shot-specified task (\cref{fig:gallery_shot}).}
We select up to six distinct shots spaced evenly across the
specified shot list. For each selected shot, we map its midpoint
proportionally onto the duration of each system's video. Each
column therefore corresponds to the same specified shot across
systems. When a scene has fewer than six shots, we show them all in
order, as in the five-shot apartment scene in \cref{fig:gallery_shot}(c).
Each system receives the full shot list with composition and
action descriptions. Above each comparison,
we give the opening of the scene description and indicate how
many of the specified shots are shown.

\medskip
\noindent\textbf{Narrative-driven task (\cref{fig:gallery_narr}).}
The input leaves the shot list to each system. We divide each
final video into six equal time intervals and sample the midpoint
of each interval, at $1/12, 3/12, \ldots, 11/12$ of its duration.
Columns thus align by relative time and may show different events
across systems. The text above each comparison is the opening
of the public narrative supplied to every system.

\section{Potential Societal Impact}
\label{sec:supp_societal}

\noindent\textbf{Source films and data use.}
The CineBench scenes are excerpts from 14 commercially released films and
are used only to derive text annotations for non-commercial research
evaluation. No system receives source frames, source video, or source audio:
every task input is text (\cref{sec:supp_baselines}), and all references are
generated from textual descriptions (\cref{tab:toolset}). We do not
redistribute film footage. The released benchmark consists of the
text annotations, the task inputs, and the ground truth, together with the
film identifiers and scene time codes needed to locate each source scene,
listed in \cref{tab:scene_inventory}. The
work involves no new recordings of people and no human-subject study.\par

\noindent\textbf{Misuse.}
CineDirector inherits the rendering capabilities of its
underlying generator. Its ability to preserve character
identity across shots may facilitate impersonation or
the fabrication of realistic events, posing risks to
individuals depicted without consent and to audiences
exposed to misleading content. Deployments should require
consent for reference images, label generated content as
synthetic, and retain the underlying generator's safeguards.

\FloatBarrier

\end{document}